\documentclass[10pt,twocolumn,letterpaper]{article}

\usepackage[pagenumbers]{cvpr}      %

\usepackage[T1]{fontenc}

\usepackage{listings}
\usepackage{tcolorbox}
\tcbuselibrary{listings,breakable,skins}
\usepackage{placeins}
\definecolor{promptblue}{HTML}{3B6EA5}   %
\definecolor{promptph}{HTML}{B5481F}     %
\lstdefinestyle{prompt}{basicstyle=\ttfamily\scriptsize, breaklines=true, breakatwhitespace=true,
  columns=fullflexible, keepspaces=true, breakindent=0.9em, postbreak={}, aboveskip=0pt, belowskip=0pt,
  moredelim=**[is][\color{promptph}\bfseries]{@}{@}}
\newtcblisting[auto counter]{promptbox}[4][]{%
  enhanced, breakable, listing only, listing options={style=prompt},
  colback=#3!4!white, colframe=#3, boxrule=0pt, leftrule=2.2pt, arc=0pt, outer arc=0pt,
  left=5pt, right=4pt, top=3pt, bottom=3pt,
  colbacktitle=#3!16!white, coltitle=black, fonttitle=\footnotesize\sffamily,
  toptitle=1.5pt, bottomtitle=1.5pt, titlerule=0pt,
  title={\textbf{Prompt~\thetcbcounter}\enspace #2\hfill{\scriptsize\color{#3!80!black}#4}},
  before skip=6pt, after skip=8pt, #1}
\makeatletter
\AtEndPreamble{\crefname{tcb@cnt@promptbox}{Prompt}{Prompts}\Crefname{tcb@cnt@promptbox}{Prompt}{Prompts}}
\makeatother

\usepackage{colortbl}
\definecolor{oursrow}{HTML}{E8F1FB}
\usepackage{tikz}
\definecolor{panelnavy}{HTML}{0D366B}
\DeclareRobustCommand{\panelnum}[1]{\tikz[baseline=(n.base)]\node[circle,fill=panelnavy,text=white,inner sep=0pt,minimum size=1.2em,font=\bfseries\scriptsize](n){#1};}
\newcolumntype{H}{>{\setbox0=\hbox\bgroup}c<{\egroup}@{}}
\newcommand{\blocktitle}[2]{\multicolumn{#1}{@{}l}{\color{gray}\small\textit{#2}}}

\newcommand{\method}{SilentZoom\xspace}

\definecolor{cvprblue}{rgb}{0.21,0.49,0.74}
\usepackage[pagebackref,breaklinks,colorlinks,allcolors=cvprblue]{hyperref}

\def\confName{CVPR}
\def\confYear{2027}

\title{Think Silently, Zoom-In Out Loud: \\Hybrid Latent Reasoning for Long-Video Agents}

\author{Ines Riahi \qquad Abduljalil Radman \qquad Jorma Laaksonen\\[-1pt]
Department of Computer Science, Aalto University, Finland\\[-1pt]
{\tt\small \{ines.riahi, abduljalil.saif, jorma.laaksonen\}@aalto.fi}\vspace*{-8pt}}

\begin{document}
\maketitle
\begin{abstract}
Latent reasoning lets multimodal models carry out intermediate reasoning steps in a continuous latent space instead of in written text.
Latent visual reasoning methods, however, largely assume that the required evidence is already in the given image or frames.
In long videos it often is not: the decisive moment may last only seconds and fall between sampled frames, yet the video agents that zoom in to find it reason entirely in written text.
We introduce \method, an agentic model that thinks silently and zooms out loud: it writes out the reasoning behind each zoom and the decisive evidence, and carries other steps as latent states.
In the training trajectories, each reasoning sentence is labelled by its role; a sentence is assigned to latent reasoning only when its role allows it and the base model predicts it with high confidence.
After supervised fine-tuning and reinforcement learning with an answer-only reward, \method improves its base model by 11.1 points on seven long-video and video-reasoning benchmarks.
Training on hybrid trajectories also outperforms training on their fully textual counterparts by 1.8 points when a small share of the reasoning is latent.
We will release the cleaned and hybrid trajectories of both the training and the held-out split, their sentence labels, and the trained model.
\end{abstract}

\section{Introduction}
\label{sec:intro}
\begin{figure}[t]
  \centering
  \includegraphics[width=\linewidth]{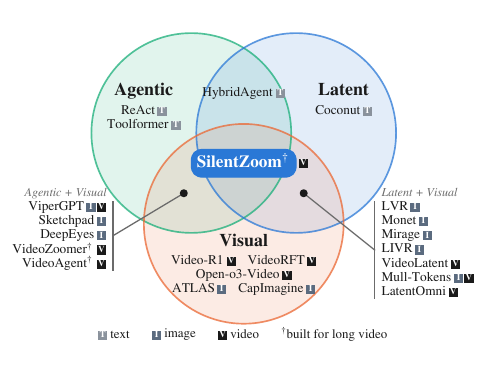}
  \caption{\textbf{Which thoughts can stay silent?} \method combines visual input, tool use, and latent reasoning. $^\dagger$\,Designed for long video.}
  \label{fig:teaser}
  \label{fig:method_map}
\end{figure}

Large language models reason better when they write out intermediate steps, and training with reinforcement learning has extended this chain-of-thought approach to long reasoning traces~\cite{wei2022chain,guo2025deepseek}.
Not every step needs words, however: latent reasoning carries some steps in a continuous latent space instead of discrete written tokens~\cite{deng2023implicit,hao2024coconut,shen2025codi}.
In vision-language models, Mirage~\cite{yang2025mirage} and LVR~\cite{li2025lvr} train latent tokens to reproduce features of helper images or of the image regions that answer the question.
Monet~\cite{wang2025monet} and ILVR~\cite{dong2026ilvr} interleave latent visual steps with written ones, and LIVR~\cite{li2025livr} learns latent tokens without intermediate targets.
These methods share one assumption: the evidence is already in the input and the latent tokens re-encode what the model can already see.

Long videos break the assumption on readily-available evidence.
A model can afford only a sparse set of frames, so a brief but decisive event is often absent from its input, and no internal reasoning can recover a moment the model never saw.
Video agents~\cite{liu2026videomind,zhang2026eva} therefore make evidence gathering part of reasoning: they decide where to look and request more frames before answering.
VideoAgent~\cite{wang2024videoagent} retrieves frames with external models, while FrameThinker~\cite{he2025framethinker}, LongVT~\cite{yang2025longvt} and VideoZoomer~\cite{ding2025videozoomer} learn to revisit selected moments after a coarse overview.
All of them reason entirely in written text between observations.
Latent reasoning for video, in contrast, has so far operated on frames sampled in advance and cannot request new ones~\cite{hu2026videolatent,liang2026storm,xia2026dylar}.

Combining evidence-gathering video agents with latent reasoning, as shown in \cref{fig:teaser}, raises a question that neither line of work alone answers: when the model must also decide where to look, which of its reasoning can be latent?
Among text-only tool-using agents, ALAR~\cite{jung2026alar} and HybridAgent~\cite{zou2026hybrid} mix written and latent steps; HybridAgent keeps tool interactions written, since latent vectors have no native path to tool calls, and restores decision-critical steps to text so that its decisions remain inspectable.
In multimodal settings, HyLaR~\cite{cheng2026hylar} interleaves written and latent steps on images without tools.
Building a video agent that writes the reasoning behind its actions, reasons silently elsewhere, reads the evidence it fetches, and is trained with reinforcement learning therefore remains open.

We address this gap with \method, a long-video agent that mixes written and latent reasoning while it gathers evidence with a temporal zoom tool (\cref{fig:overview}).
The reasoning behind each zooming operation and the decisive evidence remain written, while steps that neither guide a zoom nor decide the answer, such as restating the task or weighing the options, become latent when the base model predicts them with high confidence.
We convert existing zoom trajectories~\cite{ding2025videozoomer} into such hybrid combinations of textual and latent and train our model with supervised fine-tuning followed by reinforcement learning.
Our contributions are:
\begin{enumerate}
  \item We introduce \method, to our knowledge the first long-video agent that combines written and latent reasoning with active evidence gathering: it keeps the reasoning behind each zoom decision written, carries part of the remaining reasoning as latent states, and reads the frames it requests directly.
  \item We build a hybrid reasoning dataset for long-video tool use by labelling, in the VideoZoomer trajectories, which reasoning remains written and which becomes latent; we will release it together with the trained model.
  \item In extensive evaluations on seven long-video and video-reasoning benchmarks, our \method improves the base model by 11.1 points on average; after reinforcement learning, training on hybrid trajectories outperforms training on the same trajectories written in full when a small share of the reasoning is latent (23\% of the model-written tokens).
\end{enumerate}

\section{Related Work}
\label{sec:related}
\begin{figure*}[t]
  \centering
  \includegraphics[width=\textwidth]{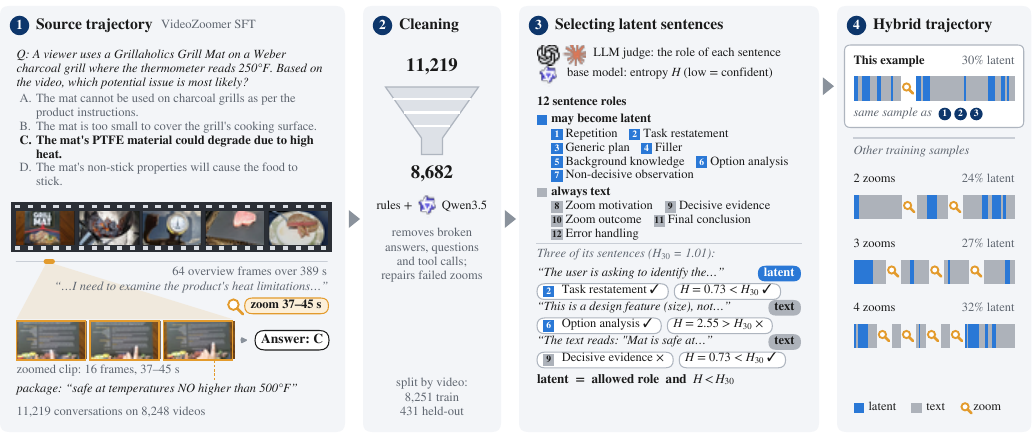}
  \caption{Data pipeline, followed on one training sample. \panelnum{1}~A source VideoZoomer trajectory: the model sees 64 overview frames, reasons, zooms into a segment, and answers. \panelnum{2}~Rules and Qwen3.5 clean the data (\cref{sec:data-cleaning}). \panelnum{3}~Two LLM judges label the role of each sentence and the base model gives its entropy $H$; a sentence becomes latent only if its role may become latent (roles 1--7) and $H < H_{30}$, the 30th percentile of $H$ (\cref{sec:data-latent}). \panelnum{4}~The example of \panelnum{1}--\panelnum{3} and three training samples with more zoom calls as hybrid trajectories (blue: latent spans, grey: written text).}
  \label{fig:data}
\end{figure*}

\paragraph{Latent reasoning.}
Latent reasoning carries intermediate computation in hidden representations without expressing every step in text.
Language models learn this through distillation from written reasoning~\cite{deng2023implicit,shen2025codi} or by progressively replacing written steps with continuous states~\cite{hao2024coconut}; learned pause tokens provide another way to add computation before an answer~\cite{goyal2023think}.
For images, methods supervise latent tokens with visual features~\cite{yang2025mirage,li2025lvr}, interleave visual latents with text~\cite{wang2025monet,dong2026ilvr}, or learn them without explicit intermediate supervision~\cite{li2025livr}.
However, causal analyses of selected visual latent models find weak dependencies between their inputs, latent tokens, and answers~\cite{li2026imagination}.
For video, Mull-Tokens uses modality-agnostic latent tokens for spatial reasoning~\cite{ray2025mulltokens}, while VideoLatent aligns latents with video and question representations~\cite{hu2026videolatent}.
Other approaches use generated-video supervision~\cite{liang2026storm}, separate perception and reasoning latents~\cite{xia2026dylar}, maintain latent visual memories~\cite{zhang2026latentvc}, or interleave text with audio-visual latents~\cite{dai2026latentomni}.
Latent visual reasoning has also been applied to video event prediction~\cite{jiang2026futurel1}.
These video methods reason over supplied observations without tool calls to retrieve additional frames during reasoning.

\paragraph{Hybrid written and latent reasoning.}
Rather than making all reasoning latent, hybrid methods keep part of it written, either by mixing latent and text tokens~\cite{su2025token} or by blending hidden states with token embeddings under reinforcement learning~\cite{yue2025hybrid}.
Which steps become latent is often decided by the model's confidence: low-entropy steps are mostly routine and can be pruned or compressed, while uncertain steps carry the content the answer depends on~\cite{li2026stepentropy,zhao2026shorthand,xu2026thinkrouter}; HyRea~\cite{zhao2026hyrea} makes the confident steps latent.
In tool-using language agents, ALAR~\cite{jung2026alar} reasons latently on routine turns and writes out its reasoning for harder decisions, and HybridAgent~\cite{zou2026hybrid} combines entropy with an LLM judge that labels each step as written or latent, keeping tool interactions written because latent vectors lack a native path to tool calls and restoring decision-critical steps to text after a critic check.
In multimodal reasoning, HyLaR~\cite{cheng2026hylar} interleaves text with visual latents and trains both with reinforcement learning, without tools, and ATLAS~\cite{guo2026atlas} uses a single token as both a visual operation and a latent reasoning step.

We bring hybrid reasoning into a multimodal tool loop. Unlike HybridAgent, whose judge assigns each step to text or latent, our judge only names the role of each sentence; as in HybridAgent, confidence comes from the base model that is then fine-tuned.

\paragraph{Tool use and video agents.}

Language models can call external tools while they reason~\cite{yao2023react,schick2023toolformer}, and visual models extend this to images by invoking vision modules, generating intermediate sketches, or cropping and enlarging image regions~\cite{suris2023vipergpt,hu2024sketchpad,zheng2025deepeyes}.
Video-R1~\cite{feng2025videor1}, VideoRFT~\cite{wang2025videorft} and Open-o3-Video~\cite{meng2025openo3} improve reasoning over pre-sampled frames with reinforcement learning but cannot request new frames.

Video agents gather evidence actively, with external retrieval and captioning models or with learned strategies~\cite{wang2024videoagent,liu2026videomind,zhang2026eva}, and some start from a coarse overview of a long video and then retrieve selected clips at finer temporal resolution~\cite{yang2025longvt,ding2025videozoomer}.

In this paper, we introduce \method, bringing selective latent reasoning to long-video question answering within an agent that interleaves written reasoning, continuous latent steps, and visual tool use. Like VideoZoomer~\cite{ding2025videozoomer}, \method starts from a coarse overview of the video and zooms into selected clips. \method extends this workflow by carrying part of its reasoning in latent steps. Our hybrid training trajectories preserve decision-critical reasoning in words while turning other sentences into latent spans according to their role and the base model's confidence. Supervised fine-tuning establishes this hybrid reasoning policy, which is then refined through reinforcement learning with an answer-only reward.

\section{Data}
\label{sec:data}

Training \method requires long-video tool-use trajectories in which part of the reasoning is latent.
We build them from the fully written VideoZoomer~\cite{ding2025videozoomer} SFT trajectories and will release the cleaned trajectories, the sentence labels, and the hybrid training set.
\Cref{fig:data} follows one training sample through this pipeline: \panelnum{1}~the source trajectory, \panelnum{2}~cleaning, \panelnum{3}~the selection of latent sentences, and \panelnum{4}~the resulting hybrid trajectories.

\paragraph{Source trajectories.}
\label{sec:data-source}
Each sample is a multi-turn conversation about one multiple-choice question from LongVideo-Reason~\cite{chen2025scaling} (\cref{fig:data}~\panelnum{1}).
The model sees 64 timestamped overview frames sampled uniformly over the video; in each turn it reasons and then either answers or calls a zoom tool on a time segment, which returns up to 16 frames of that segment.
The source data contain 11,219 conversations on 8,248 videos.

\paragraph{Cleaning.}
\label{sec:data-cleaning}
The source trajectories are cleaned in six steps, summarized in \cref{fig:data}~\panelnum{2}.
Text rules bring all final answers to one format (step~1), remove questions with blank or malformed options (step~2), shuffle the options so that each letter is the correct answer equally often (step~3), and remove conversations that misuse the zoom tool, \eg by repeating a request (step~4).
Qwen3.5-397B-A17B~\cite{qwen35} then flags broken questions and a text rule flags questions whose answer can be guessed from the options alone; both are removed (step~5).
Finally, Qwen3.5 rewrites the turns that follow failed zoom calls in the original data, with the clip of the corrected request cut from the source video (step~6).
All six steps are detailed in the supplementary material.
The remaining 8,682 samples are split by video into 8,251 questions for training and 431 held-out validation questions whose videos never appear in training.

\paragraph{Selecting latent sentences.}
\label{sec:data-latent}
At this stage, shown in \cref{fig:data}~\panelnum{3}, we decide which parts of the reasoning become latent and which remain as text.
The zoom-tool call (\texttt{<video\_zoom>}\dots\texttt{</video\_zoom>}) and the answer (\texttt{<answer>}\dots\texttt{</answer>}) that end a turn   are commands, not reasoning: they are never labelled and are always kept as text, because the zoom tool and the answer parser read them.
Two LLM judges, GPT-5.6-Luna and Claude Sonnet 5.5, assign each sentence $u$ one of 12 role labels $c(u)$.

\begin{figure}[t]
  \centering
  \includegraphics[width=\linewidth]{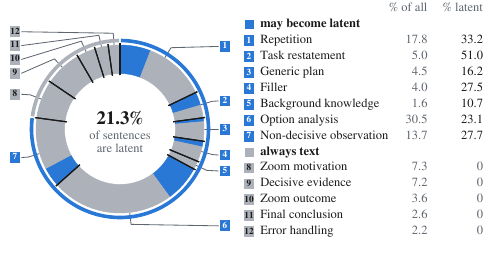}
  \caption{Sentence roles in the hybrid training set (numbered as in \cref{fig:data}). Each wedge is a role's share of the 315,397 training sentences, with the part that becomes latent in blue; the outer arc marks the roles that may become latent. Right: each role's share of all training sentences, and the share of the role's own sentences that becomes latent.}
  \label{fig:roles}
\end{figure}

Seven roles may become latent, the set $\mathcal{A}$: \emph{repetition}, \emph{task restatement}, \emph{generic plan}, \emph{filler} and \emph{background knowledge}, which add no new information about the video, and \emph{option analysis} and \emph{non-decisive observation}, which describe the video without deciding the answer.
The other five roles always remain as text, because the answer and the tool use rest on them: \emph{zoom motivation}, \emph{decisive evidence}, \emph{zoom outcome}, \emph{final conclusion} and \emph{error handling}; \emph{zoom motivation} and \emph{zoom outcome} are the reasoning before and after a zoom call, not the call itself.
A sentence $u$ becomes latent if and only if
\begin{equation}
  c(u) \in \mathcal{A} \;\wedge\; H(u) < H_k ,
\end{equation}
where $H_k$ is the $k$-th percentile of $H$ over the sentences whose role is in $\mathcal{A}$, and $H(u)$ is the mean entropy of $p_t$ over the tokens $t$ of $u$,
\begin{equation}
  H(u) = -\frac{1}{|u|} \sum_{t \in u} \sum_{v} p_t(v) \log p_t(v) .
\end{equation}
Here $p_t$ is the distribution that the base model (\cref{sec:exp-setup}) predicts for token $t$ from everything before it in the conversation: the question, the overview frames, the earlier reasoning and the zoomed clips returned so far.
Low entropy means the model is confident about the sentence.
\method uses $k = 30$ ($H_{30} = 1.01$); the effect of the role set and of $k$ is analysed in \cref{sec:exp-ablations}.
\Cref{fig:roles} shows how often each role occurs and how much of it becomes latent.

\paragraph{Hybrid trajectories.}
\label{sec:data-hybrid}
Adjacent latent sentences are merged into one latent span, and spans shorter than 16 tokens are reverted back to text.
Latent spans can appear in every turn, both before a zoom call and after the zoomed frames return; the zoom calls and the final answer themselves are always kept in the textual form.
\Cref{fig:data}~\panelnum{4} shows the example of panels \panelnum{1}--\panelnum{3} and three training samples with varying numbers of zoom calls; over the whole training set, 22.9\% of the model-written tokens lie in latent spans.

\section{\method}
\label{sec:method}
\begin{figure*}[t]
  \centering
  \includegraphics[width=\textwidth]{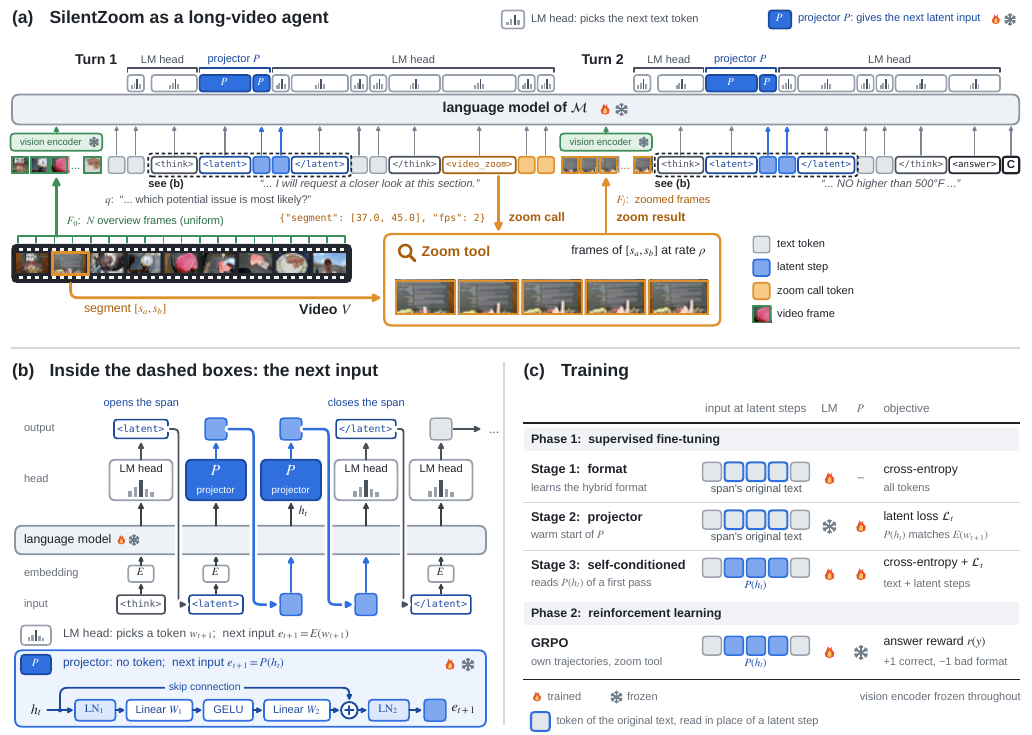}
  \caption{Overview of \method. (a)~The agent reads the question $q$, uniformly sampled overview frames $F_0$ from video $V$, and subsequent turns in one sequence. The LM head generates text tokens, while projector $P$ supplies latent inputs. Zoom calls append frames $F_j$ from segment $[s_a,s_b]$. (b)~The dashed boxes in (a), unrolled, and the architecture of $P$. (c)~Three SFT stages followed by RL with an answer-only reward.}
  \label{fig:overview}
\end{figure*}

\method is a long-video agent built on a vision-language model $\mathcal{M}$ (\cref{fig:overview}a).
Given a video and a question, $\mathcal{M}$ first reads overview frames sampled over the whole video.
It then reasons in text and replaces part of this reasoning with latent spans, which are carried in hidden states instead of written tokens.
Meanwhile, it may call a zoom tool, possibly several times; each call requests a segment of the video and returns frames of that segment.
Training has two phases (\cref{fig:overview}c): supervised fine-tuning (SFT) on the hybrid trajectories of \cref{sec:data}, in three stages, followed by reinforcement learning (RL).

\subsection{Problem formulation}
\label{sec:method-problem}

Let $V$ be a video and $q$ a question about $V$, accompanied by a set of answer options from which the model $\mathcal{M}$ must select one.
The input consists of the question $q$ and $N$ overview frames $F_0 = \{(f_i, s_i)\}_{i=1}^{N}$ sampled uniformly over $V$, where $s_i$ is the timestamp of frame $f_i$.
The frames are encoded by the vision encoder of $\mathcal{M}$ and combined with the text into a single sequence, which its language model processes from left to right (\cref{fig:overview}a).
The model then proceeds in turns: in each turn, it reasons between \texttt{<think>} and \texttt{</think>} and generates either a zoom call (\texttt{<video\_zoom>}) or an answer (\texttt{<answer>}).
A zoom call specifies a temporal segment $[s_a, s_b]$ of $V$ and a frame rate $\rho$.
The $j$-th zoom call returns a set of zoomed frames $F_j$, which are appended to the sequence before the next turn.
The resulting sequence of turns and zoomed frames forms a trajectory $y$.

\subsection{Interleaved text and latent reasoning}
\label{sec:method-latent}
Let $e_t$ denote the input embedding at sequence position $t$ and $h_t$ the last-layer hidden state of the language model $\mathcal{M}$ at that position.
The next input $e_{t+1}$ is obtained from $h_t$ in one of two ways (\cref{fig:overview}b).
(i) In text reasoning, the LM head, the output layer of the language model, maps $h_t$ to a distribution over the vocabulary; the next token $w_{t+1}$ is chosen from this distribution, and its embedding $e_{t+1} = E(w_{t+1})$, with $E$ the input embedding table, is the next input.

(ii) In latent reasoning, no token is generated; instead, the hidden state $h_t$ is used to compute the next input, as in Coconut~\cite{hao2024coconut} and CODI~\cite{shen2025codi}.
Because hidden states and token embeddings differ in norm and distribution, we use a learnable latent projector $P$ to map $h_t$ to the input embedding space, $e_{t+1} = P(h_t)$.
Following HybridAgent~\cite{zou2026hybrid}, we implement $P$ as a small residual network, shown in \cref{fig:overview}b.

During text reasoning, $\mathcal{M}$ opens a latent span by generating the token \texttt{<latent>}.
Within the span, each subsequent input is $P(h_t)$ rather than a token embedding; each such position is a latent step.
At each latent step, the LM head is applied to $h_t$ solely to determine whether to end the span.
If the most likely token is \texttt{</latent>}, that token is appended to the sequence and text reasoning resumes.
Subject to limits on span length, $\mathcal{M}$ therefore determines when to enter and exit latent reasoning.
A turn may contain multiple latent spans, as illustrated in both turns of the example in \cref{fig:data}~\panelnum{4}.

\subsection{Zoom calls}
\label{sec:method-zoom}
Based on its reasoning, $\mathcal{M}$ decides at the end of each turn whether to answer or to issue a zoom call and, in the latter case, which segment $[s_a, s_b]$ to investigate and at which frame rate $\rho$.
Latent spans are confined to the reasoning: the zoom call and the answer are always generated as text, so that the zoom tool receives each call in the format it expects.

Given a zoom call, the zoom tool~\cite{ding2025videozoomer} samples frames from $[s_a, s_b]$ at rate $\rho$ and returns them with their timestamps as the zoomed frames $F_j$ (\cref{fig:overview}a).
The zoomed frames enter the sequence in the same way as the overview frames, as images encoded by the vision encoder.

\subsection{Training}
\label{sec:method-training}
\paragraph{Phase 1: supervised fine-tuning.}

SFT uses the hybrid training trajectories of \cref{sec:data}, in which each latent span replaces consecutive reasoning sentences.
We retain the replaced sentences as the span's original text and use their tokens as supervision, assigning one token as the target for each latent step.
At step $t$, the projected hidden state $P(h_t)$ serves as the next input in place of the target token's embedding $E(w_{t+1})$.
Following HybridAgent~\cite{zou2026hybrid}, we train $P(h_t)$ to match $E(w_{t+1})$ using
\begin{equation}
  \scalebox{0.94}{$\medmuskip=2mu \thickmuskip=3mu
  \mathcal{L}_t = 1 - \cos(P(h_t), E(w_{t+1})) + \lambda\lVert P(h_t) - E(w_{t+1})\rVert^2 ,$}
  \label{eq:latent-loss}
\end{equation}
where the cosine term aligns their directions, while the squared Euclidean distance also penalizes differences in norm.
The coefficient $\lambda$ controls the relative weight of the squared distance term.
The target token at the final step of each span is \texttt{</latent>}.
SFT proceeds in three stages (\cref{fig:overview}c), following HybridAgent~\cite{zou2026hybrid}:
\begin{itemize}[leftmargin=*,itemsep=0pt,topsep=2pt]
  \item \emph{Stage 1 (format).} Every latent span is kept as its original text, and the language model is trained with next-token cross-entropy. It learns the hybrid format, including where spans open and close.
  \item \emph{Stage 2 (projector).} The language model is frozen, and only $P$ is trained, with \cref{eq:latent-loss}.
  \item \emph{Stage 3 (self-conditioned).} The language model and the projector are trained together, with the language model reading its own latent inputs.
\end{itemize}
In Stages 1 and 2 the language model reads the original text at the latent positions, whereas at inference it reads $P(h_t)$, so errors can accumulate over a span (exposure bias~\cite{bengio2015scheduled,ranzato2016sequence,zou2026hybrid}). Stage 3 therefore runs two forward passes: the first pass reads the original text at the latent positions and computes the latent inputs $P(h_t)$ there, and the second pass reads these latent inputs instead of the original text; the losses are computed on the second pass.

\paragraph{Phase 2: reinforcement learning.}
For each question, $\mathcal{M}$ generates $G$ trajectories using the zoom tool under the same limits as at test time.
We then train $\mathcal{M}$ on these trajectories using GRPO~\cite{shao2024deepseekmath}.
The reward depends only on the final answer and its format:
\begin{equation}
  r(y) = \underbrace{a(y)}_{\text{answer}} + \underbrace{f(y)}_{\text{format}},
  \label{eq:reward}
\end{equation}
where $a(y)=1$ if the answer of $y$ is correct and 0 otherwise, and $f(y)=-1$ if the final turn of $y$ lacks a well-formed answer (\texttt{<answer>} with a boxed option letter) and 0 otherwise.
Zoom calls and latent spans receive no reward of their own.
Latent steps are deterministic, so, as in HybridAgent~\cite{zou2026hybrid}, the policy gradient acts only on the sampled text tokens, including \texttt{<latent>}; the latent steps change only through the updated language model.
$P$ and the vision encoder are frozen in this phase.
Rewards with tool-use terms are compared in \cref{sec:exp-ablations}.

\section{Experiments}
\label{sec:experiments}

\subsection{Setup}
\label{sec:exp-setup}
\paragraph{Benchmarks.}
We evaluate on Video-MME~\cite{fu2024videomme}, LongVideoBench~\cite{wu2024longvideobench}, LVBench~\cite{wang2024lvbench}, MLVU~\cite{zhou2024mlvu} (dev and test), Video-MMMU~\cite{hu2025videommmu}, and LongVideo-Reason~\cite{chen2025scaling}.
Avg.\ is the mean over the seven benchmark columns.

\paragraph{Protocol.}
The base model is Qwen2.5-VL-7B~\cite{bai2025qwen25vl}, which also calculates the entropy $H$ of \cref{sec:data-latent}.
For each question, the model receives $N = 64$ overview frames with their timestamps and no subtitles.
Checkpoints are selected on the held-out split of \cref{sec:data-cleaning}.

\paragraph{Training.}
SFT uses $\lambda = 0.2$ in \cref{eq:latent-loss}, the value used by HybridAgent~\cite{zou2026hybrid}, and RL samples $G = 8$ trajectories per question.
The vision encoder is frozen in both SFT and RL.
The RL questions come from the VideoZoomer~\cite{ding2025videozoomer} RL set, after removing the questions used in SFT, every question on a held-out video, and questions flagged as broken or answer-leaking by cleaning step (5) of \cref{sec:data-cleaning}; 12,636 questions are used.

\paragraph{Baselines.}
A number of baselines are compared with \method in \cref{tab:main}.
\emph{Text-only SFT} trains on the same cleaned trajectories with every sentence written as text, and \emph{Text-only SFT + RL} adds the same RL as \method.
We also evaluate the released checkpoints of Video-R1~\cite{feng2025videor1}, VideoRFT~\cite{wang2025videorft}, Open-o3-Video~\cite{meng2025openo3} and VideoZoomer~\cite{ding2025videozoomer}, the latter both after its SFT stage and after RL.
As video latent methods, we compare with \emph{VideoLatent}~\cite{hu2026videolatent}, which releases no checkpoint and is reimplemented as closely to its paper as possible, and \emph{Mull-Tokens}~\cite{ray2025mulltokens}, run from its released checkpoint.

\paragraph{Implementation.}
Each supervised stage uses batches of 16 conversations, and RL runs for 200 steps with 64 questions per step.
The supplementary material gives the full training and evaluation settings and describes the numerical adjustments used during training.

\subsection{Benchmark results}
\label{sec:exp-main}
\Cref{tab:main} evaluates \method on long-video understanding and video reasoning against the base model and a number of existing video reasoning methods on seven benchmarks.

\begin{table*}[t]
  \centering
  \small
  \setlength{\tabcolsep}{4pt}
  \begin{tabular}{@{}l cH cc cc c c c@{}}
    \toprule
    & \multicolumn{6}{c}{Long-video understanding} & \multicolumn{2}{c}{Reasoning} & \\
    \cmidrule(lr){2-7} \cmidrule(lr){8-9}
    & & & & & \multicolumn{2}{c}{MLVU} & & & \\
    \cmidrule(lr){6-7}
    Model & Video-MME & Long & LongVideoBench & LVBench & dev & test & Video-MMMU & LongVideo-Reason & Avg. \\
    \midrule
    \blocktitle{10}{Base model} \\
    Qwen2.5-VL-7B & 53.3 & 41.8 & 48.1 & 29.2 & 51.7 & 42.0 & 50.1 & 70.1 & 49.2 \\
    \midrule
    \blocktitle{10}{Non-agentic \& non-latent} \\
    Video-R1~\cite{feng2025videor1} & 59.3 & 49.0 & 56.6 & 38.9 & 64.4 & 49.4 & \textbf{54.6} & 77.1 & 57.2 \\
    VideoRFT~\cite{wang2025videorft} & 58.3 & 47.9 & 55.3 & 35.6 & 60.0 & 45.8 & 52.1 & 77.4 & 54.9 \\
    Open-o3-Video~\cite{meng2025openo3} & 61.0 & \underline{52.0} & 57.3 & 40.7 & 67.0 & 49.2 & \underline{54.1} & 76.0 & 57.9 \\
    \midrule
    \blocktitle{10}{Agentic \& non-latent} \\
    VideoZoomer (SFT)~\cite{ding2025videozoomer} & 52.8 & 38.4 & 37.6 & 31.8 & 55.0 & 42.2 & 47.3 & 69.7 & 48.1 \\
    VideoZoomer (SFT + RL)~\cite{ding2025videozoomer} & \textbf{63.6} & \textbf{54.6} & \underline{57.7} & \textbf{43.1} & \underline{67.5} & \underline{56.4} & 52.3 & \textbf{81.8} & \textbf{60.3} \\
    \midrule
    \blocktitle{10}{Non-agentic \& latent} \\
    VideoLatent$^\dagger$~\cite{hu2026videolatent} & 61.4 & 50.7 & 55.8 & 39.6 & 65.6 & 47.4 & 45.1 & 76.1 & 55.9 \\
    Mull-Tokens~\cite{ray2025mulltokens} & 60.7 & 51.3 & 55.8 & 38.0 & 64.9 & 46.0 & 50.9 & 75.3 & 55.9 \\
    \midrule
    \blocktitle{10}{Agentic \& latent (Ours)} \\
    Text-only SFT & 53.1 & 42.3 & 39.6 & 30.0 & 53.9 & 46.8 & 44.4 & 71.3 & 48.4 \\
    Text-only SFT + RL & \underline{62.7} & 51.4 & \underline{57.7} & 40.2 & 66.9 & 52.8 & 51.0 & 78.1 & 58.5 \\
    \method (SFT) & 54.3 & 41.8 & 41.6 & 31.7 & 56.9 & 48.0 & 41.6 & 71.9 & 49.4 \\
    \rowcolor{oursrow} \method (SFT + RL) & 62.3 & 50.9 & \textbf{59.5} & \underline{42.6} & \textbf{68.0} & \textbf{58.0} & 51.6 & \underline{80.1} & \textbf{60.3} \\
    \bottomrule
  \end{tabular}
  \caption{Accuracy (\%), all evaluated by us with 64 frames (\cref{sec:exp-setup}). Baselines use their own prompts. Avg.: mean of the seven columns. Bold: best; underlined: second best. $^\dagger$Without the zoom tool, with its own larger frames and forced-answer scoring.}
  \label{tab:main}
\end{table*}

\paragraph{Overall performance.}
After SFT and RL, \method achieves an average accuracy of 60.3\%, improving over the base model by 11.1 percentage points.
The improvement extends to every benchmark, with the largest gains on LVBench (+13.4 points) and the MLVU dev and test splits (+16.3 and +16.0 points).

\paragraph{Comparison with existing methods.}
\method matches VideoZoomer's average accuracy at the reported precision (60.3\%), with higher accuracy on LongVideoBench and both MLVU splits, while VideoZoomer performs better on the remaining benchmarks.
Among methods without active evidence gathering, Open-o3-Video is the strongest on average; \method exceeds it by 2.4 points.
It also outperforms the latent-reasoning baselines VideoLatent and Mull-Tokens on every benchmark, with a 4.4-point advantage in average accuracy over each.
Published results of further latent-reasoning methods and video agents are compared in the supplementary material.

\paragraph{Comparison with text-only training.}
After RL, training on hybrid trajectories yields higher average accuracy than training on the same trajectories written entirely as text (60.3\% vs.\ 58.5\%). \method outperforms the text-only model on six of the seven benchmark columns, with Video-MME as the exception.
Among the hybrid training sets of \cref{tab:latent-amount}, only that of \method remains above text-only training after RL (\cref{sec:exp-ablations}).

\subsection{Ablations}
\label{sec:exp-ablations}
The ablations study \method's training pipeline and evaluate three design choices: which reasoning should become latent, which training stages supervised fine-tuning needs, and whether the RL reward would benefit from additional tool terms. Further ablations are reported in the supplementary material.
\begin{table}[t]
  \centering
  \small
  \setlength{\tabcolsep}{5pt}
  \begin{tabular}{@{}l r cc@{}}
    \toprule
    & Latent & \multicolumn{2}{c}{Avg.\ (\%)} \\
    \cmidrule(lr){3-4}
    Training set & (\%) & SFT & RL \\
    \midrule
    Text-only & 0.0 & 48.4 & 58.5 \\
    \midrule
    \blocktitle{4}{Five roles of $\mathcal{A}$} \\
    e50 & 14.1 & 51.0 & 54.9 \\
    \midrule
    \blocktitle{4}{All roles of $\mathcal{A}$} \\
    e30 (\method) & 22.9 & 49.4 & \textbf{60.3} \\
    e50 & 38.5 & 50.6 & 56.6 \\
    e70 & 52.7 & 50.5 & 56.7 \\
    no cut & 70.4 & 51.8 & 53.0 \\
    \bottomrule
  \end{tabular}
  \caption{Training set. Latent: share of model-written tokens in latent spans. Avg.: as in \cref{tab:main}.}
  \label{tab:latent-amount}
\end{table}

\paragraph{Which reasoning should become latent, and which should remain text?}
\Cref{tab:latent-amount} compares five hybrid training sets with text-only training on the same trajectories.
Four sets allow all seven roles of $\mathcal{A}$ (\cref{sec:data-latent}) and vary the cut: e$k$ keeps only the allowed sentences below the $k$-th percentile of their entropy, and \emph{no cut} drops this condition.
One set allows only the five roles of $\mathcal{A}$ that add no new information about the video (\emph{repetition}, \emph{task restatement}, \emph{generic plan}, \emph{filler} and \emph{background knowledge}), with the e50 cut.
After SFT, the hybrid sets lie within 2.4 points of each other (49.4--51.8\%).
After RL, e30 (\method) is best (60.3\%, 1.8 points above text-only), whereas the sets with a larger latent share fall below text-only (53.0--56.7\%) and gain less from RL (10.9 points for e30, 1.2 for \emph{no cut}).
A small share of latent reasoning can thus improve on text-only training, whereas a large share does not.

\begin{table}[t]
  \centering
  \small
  \setlength{\tabcolsep}{4pt}
  \begin{tabular}{@{}l c@{}}
    \toprule
    Training stages & Avg. \\
    \midrule
    All three stages & \textbf{50.5} \\
    w/o Stage 2 & 27.6 \\
    w/o Stage 3 & 38.6 \\
    \bottomrule
  \end{tabular}
  \caption{SFT training-stage ablation on the e70 dataset. All three stages are used in \method.}
  \label{tab:abl-sft}
\end{table}

\paragraph{Which training stages does supervised fine-tuning need?}
\Cref{tab:abl-sft} ablates the necessity of Stage~2 and Stage~3 of SFT (\cref{sec:method-training}); Stage~1 is kept in both variants.
These two stages determine how latent inputs are produced and read, so we ablate them on the e70 training dataset seen in \cref{tab:latent-amount}, in which about half of the model-generated tokens are latent (52.7\%), and evaluate directly after SFT.
Both stages are necessary.
Without Stage~2, Stage~3 starts from an untrained projector, and the average drops by 22.9 points, to 27.6\%.
Without Stage~3, the model never reads its own latent inputs during training, and the average drops by 11.9 points, to 38.6\%, in line with the exposure bias that this stage addresses.

\paragraph{Does the reward need additional tool terms?}
Tool-using agents are often trained with rewards that encourage tool calls~\cite{zheng2025deepeyes,ding2025videozoomer}.
\Cref{tab:abl-reward} studies the effects of adding such terms to the answer-only reward of \method (\cref{eq:reward}), all RL trained from the same SFT weights. The reward is now of the form:
\begin{equation}
  r^{*}(y) = \underbrace{r(y)}_{\text{\cref{eq:reward}}} + a(y)\,(\underbrace{0.5\,[n>0]}_{\text{zoom bonus}} - \underbrace{0.1\,(n-1)_+}_{\text{zoom cost}} + \underbrace{0.3\,z}_{\text{suff.}}),
  \label{eq:tool-reward}
\end{equation}
with $r(y)$ and $a(y)$ as in \cref{eq:reward}, and $n$ the number of zoom calls.
The \textit{zoom bonus} rewards calling the tool at all.
The \textit{zoom cost} charges each call after the first one, with $(n-1)_+=\max(0,n-1)$.
The \textit{sufficiency} term rewards zooming to the evidence: the model is asked the same question again, this time without tools and with only the zoomed frames instead of the overview frames. Then, $z=1$ if the model still answers correctly and $z=0$ if there were no zoom calls or the answer is incorrect.

All three tool terms apply only to correct answers and together add at most 0.8, so a correct answer always scores above a wrong one.
The answer-only reward does not suppress zooming: after RL, the model makes more zoom calls than after SFT (0.30 vs.\ 0.12 per question).
The tool terms raise this figure further, to at least one call per question, but not the accuracy: every variant with tool terms is below the answer-only reward on both MLVU test and LongVideo-Reason.
Without the zoom cost, the model zooms most often (1.28 calls per question) and is the least accurate.
The tool terms thus increase how often the model zooms without improving its accuracy.
Text-only SFT + RL uses the same reward, so the comparison in \cref{sec:exp-main} does not depend on this choice.
Further reward ablations are in the supplementary material.

\begin{table}[t]
  \centering
  \small
  \setlength{\tabcolsep}{4pt}
  \begin{tabular}{@{}l ccc c cc@{}}
    \toprule
    & \multicolumn{3}{c}{Tool terms} & Zoom & MLVU & LV- \\
    \cmidrule(lr){2-4}
    Reward & bonus & cost & suff. & calls & test & Reason \\
    \midrule
    SFT training only & & & & 0.12 & 48.0 & 71.9 \\
    Answer only & & & & 0.30 & \textbf{58.0} & \textbf{80.1} \\
    \midrule
    \blocktitle{7}{Answer + tool terms} \\
    All three & \checkmark & \checkmark & \checkmark & 1.00 & 55.2 & 78.0 \\
    w/o zoom bonus & & \checkmark & \checkmark & 1.00 & 55.4 &77.1 \\
    w/o zoom cost & \checkmark & & \checkmark & 1.28 & 52.4 &76.7 \\
    w/o sufficiency & \checkmark & \checkmark & & 1.00 & 56.6 & 78.9 \\
    \bottomrule
  \end{tabular}

  \caption{Different tool-based rewards for RL, tool terms as in \cref{eq:tool-reward}, zoom calls per benchmark question, and accuracies of MLVU test and LongVideo-Reason are shown.}
  \label{tab:abl-reward}
\end{table}

\section{Conclusions}
\label{sec:conclusion}
We presented \method, which integrates written reasoning, continuous latent states, and temporal zooming for long-video question answering.
Its hybrid training trajectories preserve tool-use reasoning and decisive evidence in text while assigning selected sentences to latent spans according to their role and the base model's predictive entropy.
\method significantly outperforms its base model by 11.1 points after supervised fine-tuning and answer-only reinforcement learning, using the same zoom tool.
Training with our mixed latent and textual hybrid trajectories also outperforms fully textual trajectories by 1.8 points after reinforcement learning.
This advantage depends on the latent share: among the evaluated training sets, the best result is obtained when 23\% of the model-written tokens are latent and 77\% remain textual.
The evaluated tool-reward RL variants increase zoom frequency but fail to surpass the accuracy achieved with answer-only rewards.
These findings support selective hybrid training for video agentic models and motivate learning which parts of reasoning to express as text and which as latent states.

\paragraph{Limitations.}
The experiments use a single backbone and a single source of training trajectories, and the assignment of reasoning steps to text or latent spans is fixed in the training data.
Future work could learn this assignment during reinforcement learning and evaluate whether the approach generalizes across backbones, datasets, and tools.

\section*{LLM Usage Statement}

LLMs were used in data construction, code development and writing.
GPT-5.6-Luna (through Codex) and Claude Sonnet 5.5 labelled the role of each reasoning sentence used to decide which sentences become latent, and Qwen3.5-397B-A17B flagged ill-posed questions and generated repaired continuations for failed tool calls; repaired and flagged samples were double-verified using Claude Opus 5.5.
Codex (mainly GPT-6-Astra and GPT-6.1-Sol) and Claude Code were used to write and debug data-processing, training and evaluation code and to run experiments, and both Claude and GPT-6.1-Sol were used to draft the paper.
All outputs were reviewed by the authors, who take full responsibility for the content of this paper.

{
    \small
    \bibliographystyle{ieeenat_fullname}
    \bibliography{main}

\begin{thebibliography}{56}
\providecommand{\natexlab}[1]{#1}
\providecommand{\url}[1]{\texttt{#1}}
\expandafter\ifx\csname urlstyle\endcsname\relax
  \providecommand{\doi}[1]{doi: #1}\else
  \providecommand{\doi}{doi: \begingroup \urlstyle{rm}\Url}\fi

\bibitem[Bai et~al.(2025)Bai, Chen, Liu, Wang, Ge, Song, Dang, Wang, Wang,
  Tang, Zhong, Zhu, Yang, Li, Wan, Wang, Ding, Fu, Xu, Ye, Zhang, Xie, Cheng,
  Zhang, Yang, Xu, and Lin]{bai2025qwen25vl}
Shuai Bai, Keqin Chen, Xuejing Liu, Jialin Wang, Wenbin Ge, Sibo Song, Kai
  Dang, Peng Wang, Shijie Wang, Jun Tang, Humen Zhong, Yuanzhi Zhu, Mingkun
  Yang, Zhaohai Li, Jianqiang Wan, Pengfei Wang, Wei Ding, Zheren Fu, Yiheng
  Xu, Jiabo Ye, Xi Zhang, Tianbao Xie, Zesen Cheng, Hang Zhang, Zhibo Yang,
  Haiyang Xu, and Junyang Lin.
\newblock {Qwen2.5-VL Technical Report}.
\newblock \emph{arXiv preprint arXiv:2502.13923}, 2025.

\bibitem[Bengio et~al.(2015)Bengio, Vinyals, Jaitly, and
  Shazeer]{bengio2015scheduled}
Samy Bengio, Oriol Vinyals, Navdeep Jaitly, and Noam Shazeer.
\newblock {Scheduled Sampling for Sequence Prediction with Recurrent Neural
  Networks}.
\newblock In \emph{NeurIPS}, 2015.

\bibitem[Chen et~al.(2026)Chen, Wang, Zhang, Li, Lu, and Fan]{chen2026macf}
Kerui Chen, Jinglu Wang, Jianrong Zhang, Ming Li, Yan Lu, and Hehe Fan.
\newblock {Scaling Video Understanding via Compact Latent Multi-Agent
  Collaboration}.
\newblock \emph{arXiv preprint arXiv:2605.00444}, 2026.

\bibitem[Chen et~al.(2025)Chen, Huang, Shi, Hu, Ye, Zhu, Liu, Molchanov, Kautz,
  Qi, Liu, Yin, Lu, and Han]{chen2025scaling}
Yukang Chen, Wei Huang, Baifeng Shi, Qinghao Hu, Hanrong Ye, Ligeng Zhu,
  Zhijian Liu, Pavlo Molchanov, Jan Kautz, Xiaojuan Qi, Sifei Liu, Hongxu Yin,
  Yao Lu, and Song Han.
\newblock {Scaling RL to Long Videos}.
\newblock In \emph{NeurIPS}, 2025.

\bibitem[Cheng et~al.(2026)Cheng, Chen, Zhang, Qin, Luo, and
  Wei]{cheng2026hylar}
Tao Cheng, Shi-Zhe Chen, Hao Zhang, Yixin Qin, Jinwen Luo, and Zheng Wei.
\newblock {HyLaR: Hybrid Latent Reasoning with Decoupled Policy Optimization}.
\newblock In \emph{ECCV}, 2026.

\bibitem[Dai et~al.(2026)Dai, Wu, Zeng, Hua, Liu, Li, Wang, Tong, Liang, Ma,
  Niu, Guo, Shi, Ding, Ji, Mei, Guan, Zhang, Wan, Fu, and
  Zhang]{dai2026latentomni}
Yifan Dai, Zhenhua Wu, Bohan Zeng, Daili Hua, Jialing Liu, Bozhou Li, Yuran
  Wang, Chengzhuo Tong, Hao Liang, Xiaochen Ma, Junbo Niu, Tianyu Guo, Yang
  Shi, Yue Ding, Yiyan Ji, Bingyin Mei, Yushuo Guan, Yuanxing Zhang, Pengfei
  Wan, Fangcheng Fu, and Wentao Zhang.
\newblock {LatentOmni: Rethinking Omni-Modal Understanding via Unified
  Audio-Visual Latent Reasoning}.
\newblock \emph{arXiv preprint arXiv:2605.22012}, 2026.

\bibitem[Deng et~al.(2023)Deng, Prasad, Fernandez, Smolensky, Chaudhary, and
  Shieber]{deng2023implicit}
Yuntian Deng, Kiran Prasad, Roland Fernandez, Paul Smolensky, Vishrav
  Chaudhary, and Stuart Shieber.
\newblock {Implicit Chain of Thought Reasoning via Knowledge Distillation}.
\newblock \emph{arXiv preprint arXiv:2311.01460}, 2023.

\bibitem[Ding et~al.(2026)Ding, Lai, Zhang, Li, Chu, and
  Yang]{ding2025videozoomer}
Yang Ding, Xin Lai, Yizhen Zhang, Wei Li, Ruihang Chu, and Yujiu Yang.
\newblock {VideoZoomer: Reinforcement-Learned Temporal Focusing for Long Video
  Reasoning}.
\newblock In \emph{ICLR}, 2026.

\bibitem[Dong et~al.(2026)Dong, Wang, Liu, Li, Hou, and Wei]{dong2026ilvr}
Shuai Dong, Siyuan Wang, Xingyu Liu, Chenglin Li, Haowen Hou, and Zhongyu Wei.
\newblock {Interleaved Latent Visual Reasoning with Selective Perceptual
  Modeling}.
\newblock In \emph{ACL}, 2026.

\bibitem[Feng et~al.(2025)Feng, Gong, Li, Guo, Wang, Peng, Wu, Zhang, Wang, and
  Yue]{feng2025videor1}
Kaituo Feng, Kaixiong Gong, Bohao Li, Zonghao Guo, Yibing Wang, Tianshuo Peng,
  Junfei Wu, Xiaoying Zhang, Benyou Wang, and Xiangyu Yue.
\newblock {Video-R1: Reinforcing Video Reasoning in MLLMs}.
\newblock In \emph{NeurIPS}, 2025.

\bibitem[Fu et~al.(2025)Fu, Dai, Luo, Li, Ren, Zhang, Wang, Zhou, Shen, Zhang,
  Chen, Li, Lin, Zhao, Li, Xu, Zheng, Chen, Shan, He, and Sun]{fu2024videomme}
Chaoyou Fu, Yuhan Dai, Yongdong Luo, Lei Li, Shuhuai Ren, Renrui Zhang, Zihan
  Wang, Chenyu Zhou, Yunhang Shen, Mengdan Zhang, Peixian Chen, Yanwei Li,
  Shaohui Lin, Sirui Zhao, Ke Li, Tong Xu, Xiawu Zheng, Enhong Chen, Caifeng
  Shan, Ran He, and Xing Sun.
\newblock {Video-MME: The First-Ever Comprehensive Evaluation Benchmark of
  Multi-modal LLMs in Video Analysis}.
\newblock In \emph{CVPR}, 2025.

\bibitem[Goyal et~al.(2024)Goyal, Ji, Rawat, Menon, Kumar, and
  Nagarajan]{goyal2023think}
Sachin Goyal, Ziwei Ji, Ankit~Singh Rawat, Aditya~Krishna Menon, Sanjiv Kumar,
  and Vaishnavh Nagarajan.
\newblock {Think before you speak: Training Language Models With Pause Tokens}.
\newblock In \emph{ICLR}, 2024.

\bibitem[Guo et~al.(2025)Guo, Yang, Zhang, et~al.]{guo2025deepseek}
Daya Guo, Dejian Yang, Haowei Zhang, et~al.
\newblock {DeepSeek-R1 Incentivizes Reasoning in LLMs through Reinforcement
  Learning}.
\newblock \emph{Nature}, 645\penalty0 (8081):\penalty0 633--638, 2025.

\bibitem[Guo et~al.(2026)Guo, Liu, Chen, and Heng]{guo2026atlas}
Ziyu Guo, Rain Liu, Xinyan Chen, and Pheng-Ann Heng.
\newblock {ATLAS: Agentic or Latent Visual Reasoning? One Word is Enough for
  Both}.
\newblock \emph{arXiv preprint arXiv:2605.15198}, 2026.

\bibitem[Hao et~al.(2025)Hao, Sukhbaatar, Su, Li, Hu, Weston, and
  Tian]{hao2024coconut}
Shibo Hao, Sainbayar Sukhbaatar, DiJia Su, Xian Li, Zhiting Hu, Jason Weston,
  and Yuandong Tian.
\newblock {Training Large Language Models to Reason in a Continuous Latent
  Space}.
\newblock In \emph{COLM}, 2025.

\bibitem[He et~al.(2026)He, Qu, Li, Huang, Liu, and Cheng]{he2025framethinker}
Zefeng He, Xiaoye Qu, Yafu Li, Siyuan Huang, Daizong Liu, and Yu Cheng.
\newblock {FrameThinker: Learning to Think with Long Videos via Multi-Turn
  Frame Spotlighting}.
\newblock In \emph{ICLR}, 2026.

\bibitem[Hu et~al.(2026{\natexlab{a}})Hu, Wu, Pu, Xiao, Yue, Li, Zhang, and
  Liu]{hu2025videommmu}
Kairui Hu, Penghao Wu, Fanyi Pu, Wang Xiao, Xiang Yue, Bo Li, Yuanhan Zhang,
  and Ziwei Liu.
\newblock {Video-MMMU: Evaluating Knowledge Acquisition from Multidisciplinary
  Professional Videos}.
\newblock In \emph{ACL}, 2026{\natexlab{a}}.

\bibitem[Hu et~al.(2024)Hu, Shi, Fu, Roth, Ostendorf, Zettlemoyer, Smith, and
  Krishna]{hu2024sketchpad}
Yushi Hu, Weijia Shi, Xingyu Fu, Dan Roth, Mari Ostendorf, Luke Zettlemoyer,
  Noah~A. Smith, and Ranjay Krishna.
\newblock {Visual Sketchpad: Sketching as a Visual Chain of Thought for
  Multimodal Language Models}.
\newblock In \emph{NeurIPS}, 2024.

\bibitem[Hu et~al.(2026{\natexlab{b}})Hu, Tang, Huang, Li, Lyu, and
  Wang]{hu2026videolatent}
Zi-Yuan Hu, Zicong Tang, Shijia Huang, Yanyang Li, Michael~R. Lyu, and Liwei
  Wang.
\newblock {VideoLatent: Video-Language Learning via Latent Self-Forcing}.
\newblock \emph{arXiv preprint arXiv:2606.22870}, 2026{\natexlab{b}}.

\bibitem[Jiang et~al.(2026)Jiang, Wu, Xia, Li, Yan, Yang, Qiao, and
  Wang]{jiang2026futurel1}
Tianxiang Jiang, Linquan Wu, Sheng Xia, Songze Li, Ziang Yan, Haoyu Yang, Yu
  Qiao, and Yi Wang.
\newblock {Imagine Before You Predict: Interleaved Latent Visual Reasoning for
  Video Event Prediction}.
\newblock In \emph{EMNLP}, 2026.

\bibitem[Jung et~al.(2026)Jung, Shi, Zhang, Zhang, and Chen]{jung2026alar}
Dongwon Jung, Peng Shi, Yi Zhang, Junshan Zhang, and Muhao Chen.
\newblock {Adaptive Latent Agentic Reasoning}.
\newblock \emph{arXiv preprint arXiv:2606.02871}, 2026.

\bibitem[Li et~al.(2026{\natexlab{a}})Li, Sun, Liu, Wang, Wu, Yu, Barsoum,
  Chen, and Liu]{li2025lvr}
Bangzheng Li, Ximeng Sun, Jiang Liu, Ze Wang, Jialian Wu, Xiaodong Yu, Emad
  Barsoum, Muhao Chen, and Zicheng Liu.
\newblock {Latent Visual Reasoning}.
\newblock In \emph{ICLR}, 2026{\natexlab{a}}.

\bibitem[Li et~al.(2026{\natexlab{b}})Li, Shang, Karlinsky, Feris, Darrell, and
  Herzig]{li2025livr}
Kelvin Li, Chuyi Shang, Leonid Karlinsky, Rogerio Feris, Trevor Darrell, and
  Roei Herzig.
\newblock {Latent Implicit Visual Reasoning}.
\newblock In \emph{CVPR}, 2026{\natexlab{b}}.

\bibitem[Li et~al.(2026{\natexlab{c}})Li, Chen, Li, Zeng, Huang, Xu, and
  Sun]{li2026imagination}
You Li, Chi Chen, Yanghao Li, Fanhu Zeng, Kaiyu Huang, Jinan Xu, and Maosong
  Sun.
\newblock {Imagination Helps Visual Reasoning, But Not Yet in Latent Space}.
\newblock In \emph{ICML}, 2026{\natexlab{c}}.

\bibitem[Li et~al.(2026{\natexlab{d}})Li, Zhong, Zheng, Wen, Xu, Cheng, Zhang,
  and Xu]{li2026stepentropy}
Zeju Li, Jianyuan Zhong, Ziyang Zheng, Xiangyu Wen, Zhijian Xu, Yingying Cheng,
  Fan Zhang, and Qiang Xu.
\newblock {Making Slow Thinking Faster: Compressing LLM Chain-of-Thought via
  Step Entropy}.
\newblock In \emph{ICLR}, 2026{\natexlab{d}}.

\bibitem[Liang et~al.(2026)Liang, Chen, Zhou, Wang, Yu, Deng, Liu, Zhang, Chen,
  Bansal, and Yao]{liang2026storm}
Yiming Liang, Yixiao Chen, Yiyang Zhou, Yixuan Wang, Shoubin Yu, Andong Deng,
  Fuxiao Liu, Qin Zhang, Chen Chen, Mohit Bansal, and Huaxiu Yao.
\newblock {STORM: Internalized Modeling for Spatial-Temporal Reasoning in
  Video-Language Models}.
\newblock \emph{arXiv preprint arXiv:2605.26014}, 2026.

\bibitem[Liu et~al.(2026)Liu, Lin, Chen, and Shou]{liu2026videomind}
Ye Liu, Kevin~Qinghong Lin, Chang~Wen Chen, and Mike~Zheng Shou.
\newblock {VideoMind: A Chain-of-LoRA Agent for Temporal-Grounded Video
  Reasoning}.
\newblock In \emph{ICLR}, 2026.

\bibitem[Meng et~al.(2026)Meng, Li, Wang, Tan, Zhang, Kong, Tong, Wang, Teng,
  Wang, and Wang]{meng2025openo3}
Jiahao Meng, Xiangtai Li, Haochen Wang, Yue Tan, Tao Zhang, Lingdong Kong,
  Yunhai Tong, Anran Wang, Zhiyang Teng, Yujing Wang, and Zhuochen Wang.
\newblock {Open-o3-Video: Grounded Video Reasoning with Explicit
  Spatio-Temporal Evidence}.
\newblock In \emph{ICML}, 2026.

\bibitem[{Qwen Team}(2026)]{qwen35}
{Qwen Team}.
\newblock {Qwen3.5: Towards Native Multimodal Agents}.
\newblock \url{https://qwen.ai/blog?id=qwen3.5}, 2026.

\bibitem[Ranzato et~al.(2016)Ranzato, Chopra, Auli, and
  Zaremba]{ranzato2016sequence}
Marc'Aurelio Ranzato, Sumit Chopra, Michael Auli, and Wojciech Zaremba.
\newblock {Sequence Level Training with Recurrent Neural Networks}.
\newblock In \emph{ICLR}, 2016.

\bibitem[Ray et~al.(2026)Ray, Abdelkader, Mao, Plummer, Saenko, Krishna,
  Guibas, and Chu]{ray2025mulltokens}
Arijit Ray, Ahmed Abdelkader, Chengzhi Mao, Bryan~A. Plummer, Kate Saenko,
  Ranjay Krishna, Leonidas Guibas, and Wen-Sheng Chu.
\newblock {Mull-Tokens: Modality-Agnostic Latent Thinking}.
\newblock In \emph{CVPR Findings}, 2026.

\bibitem[Schick et~al.(2023)Schick, Dwivedi-Yu, Dess{\`\i}, Raileanu, Lomeli,
  Hambro, Zettlemoyer, Cancedda, and Scialom]{schick2023toolformer}
Timo Schick, Jane Dwivedi-Yu, Roberto Dess{\`\i}, Roberta Raileanu, Maria
  Lomeli, Eric Hambro, Luke Zettlemoyer, Nicola Cancedda, and Thomas Scialom.
\newblock {Toolformer: Language Models Can Teach Themselves to Use Tools}.
\newblock In \emph{NeurIPS}, 2023.

\bibitem[Shao et~al.(2024)Shao, Wang, Zhu, Xu, Song, Bi, Zhang, Zhang, Li, Wu,
  and Guo]{shao2024deepseekmath}
Zhihong Shao, Peiyi Wang, Qihao Zhu, Runxin Xu, Junxiao Song, Xiao Bi, Haowei
  Zhang, Mingchuan Zhang, Y.~K. Li, Y. Wu, and Daya Guo.
\newblock {DeepSeekMath: Pushing the Limits of Mathematical Reasoning in Open
  Language Models}.
\newblock \emph{arXiv preprint arXiv:2402.03300}, 2024.

\bibitem[Shen et~al.(2025)Shen, Yan, Zhang, Hu, Du, and He]{shen2025codi}
Zhenyi Shen, Hanqi Yan, Linhai Zhang, Zhanghao Hu, Yali Du, and Yulan He.
\newblock {CODI: Compressing Chain-of-Thought into Continuous Space via
  Self-Distillation}.
\newblock In \emph{EMNLP}, 2025.

\bibitem[Shi et~al.(2026)Shi, Di, Chen, Wang, Cai, Jiang, Hu, and
  Xie]{shi2026weaver}
Yudi Shi, Shangzhe Di, Qirui Chen, Qinian Wang, Jiayin Cai, Xiaolong Jiang, Yao
  Hu, and Weidi Xie.
\newblock {Weaver: End-to-End Agentic System Training for Video Interleaved
  Reasoning}.
\newblock In \emph{CVPR Findings}, 2026.

\bibitem[Su et~al.(2025)Su, Zhu, Xu, Jiao, Tian, and Zheng]{su2025token}
DiJia Su, Hanlin Zhu, Yingchen Xu, Jiantao Jiao, Yuandong Tian, and Qinqing
  Zheng.
\newblock {Token Assorted: Mixing Latent and Text Tokens for Improved Language
  Model Reasoning}.
\newblock In \emph{ICML}, 2025.

\bibitem[Sur{\'\i}s et~al.(2023)Sur{\'\i}s, Menon, and
  Vondrick]{suris2023vipergpt}
D{\'\i}dac Sur{\'\i}s, Sachit Menon, and Carl Vondrick.
\newblock {ViperGPT: Visual Inference via Python Execution for Reasoning}.
\newblock In \emph{ICCV}, 2023.

\bibitem[Wang et~al.(2025{\natexlab{a}})Wang, Yu, Yuan, Mao, and
  Zhou]{wang2025videorft}
Qi Wang, Yanrui Yu, Ye Yuan, Rui Mao, and Tianfei Zhou.
\newblock {VideoRFT: Incentivizing Video Reasoning Capability in MLLMs via
  Reinforced Fine-Tuning}.
\newblock In \emph{NeurIPS}, 2025{\natexlab{a}}.

\bibitem[Wang et~al.(2026)Wang, Shi, Wang, Zhang, Wan, Gai, Ying, and
  Wang]{wang2025monet}
Qixun Wang, Yang Shi, Yifei Wang, Yuanxing Zhang, Pengfei Wan, Kun Gai,
  Xianghua Ying, and Yisen Wang.
\newblock {Monet: Reasoning in Latent Visual Space Beyond Image and Language}.
\newblock In \emph{CVPR}, 2026.

\bibitem[Wang et~al.(2025{\natexlab{b}})Wang, He, Hong, Cheng, Zhang, Qi, Ding,
  Gu, Huang, Xu, Dong, and Tang]{wang2024lvbench}
Weihan Wang, Zehai He, Wenyi Hong, Yean Cheng, Xiaohan Zhang, Ji Qi, Ming Ding,
  Xiaotao Gu, Shiyu Huang, Bin Xu, Yuxiao Dong, and Jie Tang.
\newblock {LVBench: An Extreme Long Video Understanding Benchmark}.
\newblock In \emph{ICCV}, 2025{\natexlab{b}}.

\bibitem[Wang et~al.(2024)Wang, Zhang, Zohar, and
  Yeung-Levy]{wang2024videoagent}
Xiaohan Wang, Yuhui Zhang, Orr Zohar, and Serena Yeung-Levy.
\newblock {VideoAgent: Long-form Video Understanding with Large Language Model
  as Agent}.
\newblock In \emph{ECCV}, 2024.

\bibitem[Wei et~al.(2022)Wei, Wang, Schuurmans, Bosma, Ichter, Xia, Chi, Le,
  and Zhou]{wei2022chain}
Jason Wei, Xuezhi Wang, Dale Schuurmans, Maarten Bosma, Brian Ichter, Fei Xia,
  Ed Chi, Quoc~V. Le, and Denny Zhou.
\newblock {Chain-of-Thought Prompting Elicits Reasoning in Large Language
  Models}.
\newblock In \emph{NeurIPS}, 2022.

\bibitem[Wu et~al.(2024)Wu, Li, Chen, and Li]{wu2024longvideobench}
Haoning Wu, Dongxu Li, Bei Chen, and Junnan Li.
\newblock {LongVideoBench: A Benchmark for Long-context Interleaved
  Video-Language Understanding}.
\newblock In \emph{NeurIPS}, 2024.

\bibitem[Xia et~al.(2026)Xia, Xiao, Zou, Ordonez, and Chen]{xia2026dylar}
Haotian Xia, Zilin Xiao, Junbo Zou, Vicente Ordonez, and Hanjie Chen.
\newblock {Perception Before Reasoning: Dynamic Latent Reasoning for Video
  Understanding and Question Answering}.
\newblock \emph{arXiv preprint arXiv:2608.04124}, 2026.

\bibitem[Xu et~al.(2026)Xu, Yu, Chen, Wang, McAuley, and
  Mitra]{xu2026thinkrouter}
Xin Xu, Tong Yu, Xiang Chen, Haoliang Wang, Julian McAuley, and Saayan Mitra.
\newblock {ThinkRouter: Efficient Reasoning via Routing Thinking between Latent
  and Discrete Spaces}.
\newblock \emph{arXiv preprint arXiv:2602.11683}, 2026.

\bibitem[Yang et~al.(2026{\natexlab{a}})Yang, Wang, Zhang, Wu, Leng, Zhang, Li,
  Qin, Lu, Li, and Bing]{yang2025longvt}
Zuhao Yang, Sudong Wang, Kaichen Zhang, Keming Wu, Sicong Leng, Yifan Zhang, Bo
  Li, Chengwei Qin, Shijian Lu, Xingxuan Li, and Lidong Bing.
\newblock {LongVT: Incentivizing ``Thinking with Long Videos'' via Native Tool
  Calling}.
\newblock In \emph{CVPR}, 2026{\natexlab{a}}.

\bibitem[Yang et~al.(2026{\natexlab{b}})Yang, Yu, Chen, Shen, and
  Gan]{yang2025mirage}
Zeyuan Yang, Xueyang Yu, Delin Chen, Maohao Shen, and Chuang Gan.
\newblock {Machine Mental Imagery: Empower Multimodal Reasoning with Latent
  Visual Tokens}.
\newblock In \emph{CVPR}, 2026{\natexlab{b}}.

\bibitem[Yao et~al.(2023)Yao, Zhao, Yu, Du, Shafran, Narasimhan, and
  Cao]{yao2023react}
Shunyu Yao, Jeffrey Zhao, Dian Yu, Nan Du, Izhak Shafran, Karthik Narasimhan,
  and Yuan Cao.
\newblock {ReAct: Synergizing Reasoning and Acting in Language Models}.
\newblock In \emph{ICLR}, 2023.

\bibitem[Yue et~al.(2025)Yue, Jin, Zeng, Zhuang, Qin, Yoon, Shang, Han, and
  Wang]{yue2025hybrid}
Zhenrui Yue, Bowen Jin, Huimin Zeng, Honglei Zhuang, Zhen Qin, Jinsung Yoon,
  Lanyu Shang, Jiawei Han, and Dong Wang.
\newblock {Hybrid Latent Reasoning via Reinforcement Learning}.
\newblock In \emph{NeurIPS}, 2025.

\bibitem[Zhang et~al.(2026{\natexlab{a}})Zhang, Wang, Wang, Tang, Zheng, Duan,
  Lu, Deng, and Lu]{zhang2026eva}
Yaolun Zhang, Ruohui Wang, Jiahao Wang, Yepeng Tang, Xuanyu Zheng, Haonan Duan,
  Hao Lu, Hanming Deng, and Lewei Lu.
\newblock {EVA: Efficient Reinforcement Learning for End-to-End Video Agent}.
\newblock In \emph{CVPR}, 2026{\natexlab{a}}.

\bibitem[Zhang et~al.(2026{\natexlab{b}})Zhang, Xu, Wu, Li, Yin, Sun, and
  Yu]{zhang2026latentvc}
Yongheng Zhang, Zhipeng Xu, Hao Wu, Yinghui Li, Di Yin, Xing Sun, and Philip~S.
  Yu.
\newblock {Latent Visual Cache for Video Reasoning}.
\newblock \emph{arXiv preprint arXiv:2607.02607}, 2026{\natexlab{b}}.

\bibitem[Zhao et~al.(2026{\natexlab{a}})Zhao, Xu, Sahoo, Xiong, and
  Li]{zhao2026hyrea}
Yiran Zhao, Yuhui Xu, Doyen Sahoo, Caiming Xiong, and Junnan Li.
\newblock {Learning to Reason over Continuous Tokens with Reinforcement
  Learning}.
\newblock In \emph{ICLR}, 2026{\natexlab{a}}.

\bibitem[Zhao et~al.(2026{\natexlab{b}})Zhao, Land, Bikel, and
  Alshikh]{zhao2026shorthand}
Zhenyu Zhao, Sander Land, Daniel~M. Bikel, and Waseem Alshikh.
\newblock {Shorthand for Thought: Compressing LLM Reasoning via Entropy-Guided
  Supertokens}.
\newblock In \emph{COLM}, 2026{\natexlab{b}}.

\bibitem[Zheng et~al.(2026)Zheng, Yang, Hong, Zhao, Xu, Yang, Shen, and
  Yu]{zheng2025deepeyes}
Ziwei Zheng, Michael Yang, Jack Hong, Chenxiao Zhao, Guohai Xu, Le Yang, Chao
  Shen, and Xing Yu.
\newblock {DeepEyes: Incentivizing ``Thinking with Images'' via Reinforcement
  Learning}.
\newblock In \emph{ICLR}, 2026.

\bibitem[Zhou et~al.(2025)Zhou, Shu, Zhao, Wu, Liang, Xiao, Qin, Yang, Xiong,
  Zhang, Huang, and Liu]{zhou2024mlvu}
Junjie Zhou, Yan Shu, Bo Zhao, Boya Wu, Zhengyang Liang, Shitao Xiao, Minghao
  Qin, Xi Yang, Yongping Xiong, Bo Zhang, Tiejun Huang, and Zheng Liu.
\newblock {MLVU: Benchmarking Multi-task Long Video Understanding}.
\newblock In \emph{CVPR}, 2025.

\bibitem[Zou et~al.(2026)Zou, Qi, Chen, Bianchi, Zhu, Lu, He, and
  Zou]{zou2026hybrid}
Jiaru Zou, Yunzhe Qi, Sirui Chen, Federico Bianchi, Shang Zhu, Pan Lu, Jingrui
  He, and James Zou.
\newblock {Hybrid Reasoning Agents}.
\newblock \emph{arXiv preprint arXiv:2610.18861}, 2026.

\end{thebibliography}
}

\clearpage
\onecolumn
{\centering\Large\textbf{\thetitle}\\
\vspace{0.5em}Supplementary Material\\
\vspace{1.0em}\par}

\section{Data cleaning}
\label{sec:suppl-cleaning}

We sourced 11,219 supervised fine-tuning trajectories covering 8,248 videos from the VideoZoomer release~\cite{ding2025videozoomer}. The multiple-choice questions in these trajectories come from LongVideo-Reason~\cite{chen2025scaling} (\cref{sec:data-source}).
\Cref{tab:cleaning} summarises our six cleaning steps introduced in \cref{sec:data-cleaning}.
Steps 1--4 use deterministic text rules.
Steps 5 and 6 use Qwen3.5-397B-A17B~\cite{qwen35}. We reproduce its prompts in \cref{prompt:qcheck,prompt:failclass,prompt:guide}, with placeholders highlighted.

\begin{table*}[!htbp]
  \centering
  \footnotesize
  \setlength{\tabcolsep}{4pt}
  \renewcommand{\arraystretch}{1.15}
  \begin{tabular}{@{}l p{0.10\textwidth} p{0.22\textwidth} p{0.27\textwidth} p{0.13\textwidth} r r@{}}
    \toprule
    & Step & Problem in the source data & Action & Method & Removed & Remaining \\
    \midrule
    1 & Answer format & Final answers in at least seven formats; a simple parser finds no option letter in 1,602 trajectories & Extract the selected option from the model's text only, without the reference answer; remove trajectories whose answer is missing or disagrees with the reference; rewrite the final turn in one format & Rules & 280 & 10,939 \\
    2 & Malformed questions & Blank, duplicate or unlabelled options, a missing correct option, or options that are fragments of the generator's reasoning & Remove the trajectory & Rules & 520 & 10,419 \\
    3 & Answer positions & The correct answer is B in 41.5\% of the trajectories (B or C in 71\%) & Permute the options in 8,089 trajectories and remap the letters in the reasoning; keep the order in 2,330 with position references or ambiguous letters (\eg ``Scene B'') & Rules & 0 & 10,419 \\
    4 & Tool misuse & Duplicate zoom requests, answers inside zoom turns, windows outside the video, clips described after failed calls, inconsistent option choices, repeated sentences & Remove the trajectory & Rules & 346 & 10,073 \\
    \midrule
    5a & Malformed options & Malformed options that the rules of step 2 miss, \eg timestamp headings copied from the generator's notes & Remove the trajectory & Qwen3.5 (\cref{prompt:qcheck}) & 1,120 & 8,953 \\
    5b & Answer cues & The correct option can be recognised by its form alone & Remove the trajectory if the correct option is the only one without \texttt{**bold**} markers, or shorter than 40\% of the next-shortest option (when that one exceeds 40 characters); such an option is correct in 94\% and 87\% of cases, against 25\% by chance & Rules & 145 & 8,808 \\
    \midrule
    6a & Error messages & A failed zoom call (two requests in one turn, more than 16 frames, a clip under one frame, invalid JSON) returns an empty error message & Rewrite the 437 empty messages to state the cause & Rules & 0 & 8,808 \\
    6b & Ignored failures & 316 turns answer directly after a failed call, often as if a clip had arrived & Keep the 26 turns that acknowledge the failure; send the other 290 to repair (6c), except 35 already removed in step 5 & Qwen3.5 (\cref{prompt:failclass}) & 0 & 8,808 \\
    6c & Repair & The 255 remaining continuations that ignore the failure; all failed because of two requests in one turn or more than 16 frames & Correct the request (keep the last valid request, or lower the frame rate to at most 16 frames), cut its clip from the source video, and let Qwen3.5 regenerate the continuation without the reference answer, guided by a note placed after the clip frames (\cref{prompt:guide}; removed from the training data); keep it only if the answer is correct (208 of 255) and every clip description matches the clip frames (129 of 208) & Rules and Qwen3.5 (\cref{prompt:guide}) & 126 & 8,682 \\
    \bottomrule
  \end{tabular}
  \caption{The six cleaning steps; steps 5 and 6 are split into their parts. The initial dataset contains 11,219 trajectories. Removed: trajectories removed by the row; Remaining: trajectories after it. Qwen3.5: Qwen3.5-397B-A17B; its prompts are \cref{prompt:qcheck,prompt:failclass,prompt:guide}.}
  \label{tab:cleaning}
\end{table*}

\begin{promptbox}[label=prompt:qcheck]{Question check}{promptblue}{Qwen3.5 $\cdot$ step 5}
Below is a multiple-choice question from a video question-answering dataset. Some questions in this dataset were generated badly: an option may be blank, may be a piece of explanation or reasoning instead of an answer (for example "##### From [0:01:00 to 0:01:10]:", "- The lack of explicit cues ... rules out B", "Neither segment critiques consumerism (A) nor ..., making C the correct answer"), may refer to other options by letter, or may contain leftover formatting such as "**" or "#####". Normal answers can be phrases, sentences, names, titles in italics, or timestamps.

QUESTION AND OPTIONS:
@{question}@

Is any option broken in this way? Reply with JSON only:
{"broken": "yes" or "no", "options": ["letters of broken options"], "reason": "at most 20 words"}
\end{promptbox}

\begin{promptbox}[label=prompt:failclass]{Failure classification}{promptblue}{Qwen3.5 $\cdot$ step 6}
In a training example for a video question-answering agent, the agent requested a high-frame-rate clip but the request failed (the tool returned an error and no frames). Below: the end of the agent's reasoning before the request, the tool's error message, and the agent's next turn.

REASONING BEFORE THE REQUEST (end):
@{before}@

TOOL REPLY:
@{tool}@

AGENT'S NEXT TURN (start):
@{after}@

Classify the next turn:
- "coherent_fallback": it recognises that the request failed (or that no new frames arrived) and explains why the frames it already has are enough to answer, or answers explicitly from those frames while noting the clip is unavailable.
- "ignores_failure": it carries on as if nothing happened (starts its analysis over, or never mentions the failed request), or it describes clip content it never received.
Reply with JSON only: {"label": "...", "reason": "at most 25 words"}
\end{promptbox}

\begin{promptbox}[label=prompt:guide]{Repair note (generation only)}{promptblue}{Qwen3.5 $\cdot$ step 6}
[Instruction for writing your next turn - not part of the tool output] Begin with <think>. First describe what the clip frames above actually show, citing their timestamps, and say whether they show what you requested them for; if they do not, say so plainly and do not claim details you cannot see. Do not restart your analysis from scratch: continue from your previous turn. Then either request one more clip with <video_zoom> (if you still need it) or finish with </think> and <answer>\boxed{X}</answer> where X is the option letter.
\end{promptbox}

\clearpage
\noindent
\begin{minipage}[t]{0.47\linewidth}
  \vspace{0pt}

\paragraph{RL question filtering.}
For the RL experiments in \cref{sec:exp-setup}, we filtered the VideoZoomer RL data to obtain 12,636 training questions. \Cref{tab:rl-data} lists the filters and the number of questions remaining after each step.
\end{minipage}\hfill%
\begin{minipage}[t]{0.50\linewidth}
  \vspace{0pt}
  \centering
  \small
  \setlength{\tabcolsep}{5pt}
  \begin{tabular}{@{}lrr@{}}
    \toprule
    Filter & Removed & Remaining \\
    \midrule
    RL set of VideoZoomer~\cite{ding2025videozoomer} & & 49,974 \\
    Question also in the SFT data & 10,437 & 39,537 \\
    Video of the held-out split & 642 & 38,895 \\
    Malformed question (rules of step 2) & 1,680 & 37,215 \\
    Answer cue (rules of step 5b) & 848 & 36,367 \\
    Video not in the SFT data & 23,648 & 12,719 \\
    Unreadable frames & 19 & 12,700 \\
    Held back to monitor training & 64 & 12,636 \\
    \bottomrule
  \end{tabular}
  \captionof{table}{Sequential filters for the VideoZoomer RL questions from LongVideo-Reason (\cref{tab:cleaning}). We shuffle the answer options after filtering.}
  \label{tab:rl-data}
\end{minipage}\par

\FloatBarrier
\section{Sentence roles and latent selection}
\label{sec:suppl-labelling}
\begin{figure}[!htbp]
  \centering
  \includegraphics[width=0.6\linewidth]{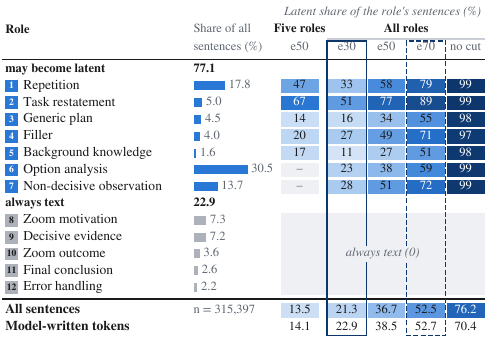}
  \caption{Sentence roles (numbered as in \cref{fig:data}): share of the 315,397 training sentences and, for each training set, the share of each role's sentences that becomes latent (e$k$: entropy cut at the $k$-th percentile; five or all roles of $\mathcal{A}$, as in \cref{tab:latent-amount}). The solid outline marks e30, the primary training set. The dashed outline marks e70, used for additional ablations.}
  \label{fig:categories}
\end{figure}

\Cref{tab:labelling} shows how we split reasoning text into sentences, label each sentence by role, and select sentences for latent reasoning (\cref{sec:data-latent}). Both judges use the instructions in \cref{prompt:luna}. For the five training sets compared in \cref{tab:latent-amount}, we show the share of sentences selected for latent reasoning by role in \cref{fig:categories}.

\begin{table}[!htbp]
  \centering
  \footnotesize
  \setlength{\tabcolsep}{3pt}
  \renewcommand{\arraystretch}{1.15}
  \begin{tabular}{@{}p{0.17\linewidth} p{0.53\linewidth} p{0.26\linewidth}@{}}
    \toprule
    Step & Procedure & Model \\
    \midrule
    Sentences & Split each model turn at line breaks and sentence boundaries; merge pieces shorter than 40 characters with a neighbour & Rules \\
    Judge input & Each conversation as text without frames, every sentence marked \texttt{[[U<id>]]}\dots\texttt{[[/U<id>]]} & Rules \\
    Role labels & One of the 12 roles of \cref{fig:data} per sentence (\cref{prompt:luna}) & GPT-5.6-Luna or Claude Sonnet 5.5 \\
    Entropy & Mean token entropy $H(u)$ of each sentence & Qwen2.5-VL-7B \\
    Selection & Latent if the role may become latent and $H(u) < H_k$; adjacent latent sentences form one span & Rules \\
    \bottomrule
  \end{tabular}
  \caption{From reasoning text to latent spans (\cref{sec:data-latent}). $H_k$: $k$-th percentile of $H(u)$ over the training sentences whose role may become latent in the respective set. The prompt of \cref{prompt:luna} is given in its original wording.}
  \label{tab:labelling}
\end{table}

\begin{promptbox}[label=prompt:luna]{Sentence roles}{promptblue}{GPT-5.6-Luna, Sonnet 5.5}
You are annotating a training trajectory of a video question-answering agent. The agent sees 64 overview frames of a video, reasons inside <think>, may request a short high-frame-rate clip with <video_zoom>, receives the clip frames (or an error), and finally answers a multiple-choice question. Each piece of the agent's reasoning is marked [[U<id>]]...[[/U<id>]]. Give EVERY marked unit exactly one category. Judge each unit by what it does at that point of the trajectory.

- task_restatement: restates the question, the options or the task.
- plan_generic: a generic statement of what to do next, not tied to a specific interval or detail ("I will analyze the frames", "Let's evaluate the options", "Let me check the video again").
- observation: the first statement of something seen in the overview frames (a caption, object, person, action, number), when it is NOT the evidence the final answer rests on.
- decisive_evidence: the first statement of an observation that the final answer actually rests on.
- option_analysis: weighing options or interpretations, ruling an option in or out with a reason, comparing scenes, combining evidence from several frames, intermediate inferences. (Use final_conclusion only for the final commitment.)
- background_knowledge: general world knowledge not read from the frames (film plots, facts about brands, typical practices).
- zoom_motivation: why a clip is needed, why this interval or frame rate is chosen, or a decision that no clip is needed.
- zoom_outcome: what a returned clip showed, or that it did not show what was looked for (also when it confirms something seen before).
- error_handling: diagnosis of a tool error or of an incorrect previous request, and how the request is changed.
- final_conclusion: the last statement that commits to the chosen answer, directly before the answer. Earlier statements of the same conclusion are repetition.
- repetition: repeats content (an observation, verdict or conclusion) already stated EARLIER in this trajectory, for example in a second analysis pass or a recap ("Here is a breakdown", "Reasoning:", "The correct answer is X" before a recap). Set "rep" to the id of the earlier unit it repeats. The FIRST statement of anything is never repetition.
- filler: headers, transitions or hedges with no content ("**Evaluate the options:**", "This is a key point."), and garbled or off-topic text.
"rep" is null unless cat is repetition. "why": at most 10 words. Do not run any commands; answer with the JSON only.
\end{promptbox}

\FloatBarrier
\section{Training and evaluation details}
\label{sec:suppl-settings}

\begin{table*}[!htbp]
  \centering
  \small
  \setlength{\tabcolsep}{4pt}
  \renewcommand{\arraystretch}{1.1}
  \begin{tabular*}{\linewidth}{@{\extracolsep{\fill}}p{0.18\linewidth}p{0.19\linewidth}p{0.19\linewidth}p{0.17\linewidth}p{0.17\linewidth}@{}}
    \toprule
    \multicolumn{5}{@{}l}{\textbf{Supervised fine-tuning}} \\
    & & \multicolumn{3}{c@{}}{\method} \\
    \cmidrule(lr){3-5}
    & \textbf{Text-only SFT} & \textbf{Stage 1}\newline Format & \textbf{Stage 2}\newline Projector & \textbf{Stage 3}\newline Self-conditioned \\
    \midrule
    Initialization & \multicolumn{2}{l}{Qwen2.5-VL-7B-Instruct} & Stage 1 & Stage 2 \\
    Trainable modules & Language model & Language model & Latent projector & Both \\
    LR, language model & $7\times10^{-6}$ & $7\times10^{-6}$ & -- & $7\times10^{-6}$ \\
    LR, latent projector & -- & -- & $2\times10^{-4}$ & $5\times10^{-5}$ \\
    Duration & 1 epoch & 1 epoch & 2 epochs & 1 epoch \\
    GPUs & 8 (2 accumulation steps) & 16 & 16 & 16 \\
    \addlinespace
    Training set & \multicolumn{4}{l}{8,250 conversations} \\
    Batch size & \multicolumn{4}{l}{16 conversations} \\
    Optimizer & \multicolumn{4}{l}{AdamW, $\beta=(0.9,0.95)$, weight decay 0, gradient clipping 1.0} \\
    LR schedule & \multicolumn{4}{l}{10\% linear warm-up, then cosine decay} \\
    \bottomrule
  \end{tabular*}
  \caption{Supervised fine-tuning (SFT) settings.}
  \label{tab:settings}
\end{table*}

\paragraph{Training.}
The SFT settings are listed in \cref{tab:settings}.
SFT and RL use bf16 with a context limit of 24,576 tokens, including video frames. RL samples eight trajectories per question in batches of 64 questions.

\paragraph{Evaluation.}
The standard overview uses 64 evenly spaced frames at $422\times237$ pixels. The zoom tool allows up to six calls and returns up to 16 frames per call at the same resolution. We decode greedily with a joint budget of 4,096 text and latent steps per question. A latent span ends on \texttt{</latent>} after at least 16 steps or at the 256-step cap.

\paragraph{Platform-specific numerical issues.}
On PyTorch 2.5.1 with ROCm 6.2, fused scaled dot-product attention produced oversized gradients, and unfused attention exceeded available memory on long trajectories. During training, we computed full attention in float32 in blocks of 1,024 query positions and recomputed the blocks during backpropagation. Fused attention agreed with the unfused reference in forward checks, so we used it for evaluation.

Qwen2.5-VL's 3D patch embedding produced incorrect and nondeterministic outputs in our tests. We used an equivalent matrix multiplication for training, evaluation, and entropy estimation.

\FloatBarrier
\section{Comparison with published results}
\label{sec:suppl-sota}

For \cref{tab:main}, we evaluated released checkpoints for Video-R1, VideoRFT, Open-o3-Video, VideoZoomer (SFT and SFT + RL), and Mull-Tokens, and reimplemented VideoLatent. On the same seven benchmarks, \cref{tab:sota} reports published scores for 7B models grouped by whether they are agentic and whether they use latent reasoning.

\newcommand{\alignedbenchmarkscore}[2]{%
  \begingroup
  \setbox0=\hbox{\textsuperscript{#2}}%
  \kern\wd0 #1\box0%
  \endgroup
}

\begin{table*}[!htbp]
  \centering
  \small
  \setlength{\tabcolsep}{3pt}
  \resizebox{\ifdim\width>\linewidth\linewidth\else\width\fi}{!}{%
  \begin{tabular}{@{}l c ccccc cc@{}}
    \toprule
    & & \multicolumn{5}{c}{Long-video understanding} & \multicolumn{2}{c}{Reasoning} \\
    \cmidrule(lr){3-7} \cmidrule(lr){8-9}
    & & & & & \multicolumn{2}{c}{MLVU} & & \\
    \cmidrule(lr){6-7}
    Model & Input frames & Video-MME & LongVideoBench & LVBench & {\footnotesize dev} & {\footnotesize test} & Video-MMMU & LongVideo-Reason \\
    \midrule
    \blocktitle{9}{Base model} \\
    Qwen2.5-VL-7B~\cite{bai2025qwen25vl} & 64 & 53.3 & 48.1 & 29.2 & 51.7 & 42.0 & 50.1 & 70.1 \\
    \midrule
    \blocktitle{9}{Non-agentic \& non-latent} \\
    Video-R1~\cite{feng2025videor1} & 64 & 61.4 & \alignedbenchmarkscore{57.6}{\cite{hu2026videolatent}} & \alignedbenchmarkscore{40.5}{\cite{shi2026weaver}} & \alignedbenchmarkscore{64.4}{*} & \alignedbenchmarkscore{42.5}{\cite{shi2026weaver}} & 52.4 & \alignedbenchmarkscore{68.9}{\cite{meng2025openo3}} \\
    Open-o3-Video~\cite{meng2025openo3} & 64 & 63.6 & \alignedbenchmarkscore{59.7}{\cite{hu2026videolatent}} & \alignedbenchmarkscore{40.7}{*} & \alignedbenchmarkscore{67.0}{*} & \alignedbenchmarkscore{49.2}{*} & 52.3 & 69.4 \\
    VideoZoomer (no zoom)~\cite{ding2025videozoomer} & 64 & -- & 52.7 & 38.7 & 65.0 & 52.6 & -- & 64.8 \\
    \midrule
    \blocktitle{9}{Agentic \& non-latent} \\
    VideoZoomer (SFT)~\cite{ding2025videozoomer} & 64 & 54.4 & 42.0 & 26.0 & 56.4 & 45.6 & 46.6 & 63.3 \\
    VideoZoomer (SFT + RL)~\cite{ding2025videozoomer} & 64 & 65.2 & 57.7 & 41.5 & 68.8 & 55.8 & 52.2 & 80.3 \\
    EVA~\cite{zhang2026eva} & NR & 60.2 & 55.0 & 43.3 & 68.3 & -- & -- & -- \\
    VideoMind~\cite{liu2026videomind} & NR & 58.2 & 56.3 & 40.8 & 64.4 & -- & -- & -- \\
    \midrule
    \blocktitle{9}{Non-agentic \& latent} \\
    VideoLatent~\cite{hu2026videolatent} & 64 & 63.8 & 60.1 & \alignedbenchmarkscore{39.6}{*} & \alignedbenchmarkscore{65.6}{*} & \alignedbenchmarkscore{47.4}{*} & \alignedbenchmarkscore{45.1}{*} & \alignedbenchmarkscore{76.1}{*} \\
    Mull-Tokens~\cite{ray2025mulltokens}\textsuperscript{\cite{hu2026videolatent}} & 64 & 62.1 & 58.3 & \alignedbenchmarkscore{38.0}{*} & \alignedbenchmarkscore{64.9}{*} & \alignedbenchmarkscore{46.0}{*} & \alignedbenchmarkscore{50.9}{*} & \alignedbenchmarkscore{75.3}{*} \\
    STORM~\cite{liang2026storm} & 32 & 61.0 & -- & -- & -- & -- & -- & -- \\
    DyLaR~\cite{xia2026dylar} & 16 & 59.8 & 57.4 & 41.2 & -- & -- & -- & 74.6 \\
    MACF~\cite{chen2026macf} & 6$\times$16 & 58.2 & 52.5 & 37.7 & -- & 47.6 & -- & -- \\
    \midrule
    \blocktitle{9}{Agentic \& latent (Ours)} \\
    \rowcolor{oursrow} \method (SFT + RL) & 64 & 62.3 & 59.5 & 42.6 & 68.0 & 58.0 & 51.6 & 80.1 \\
    \bottomrule
  \end{tabular}}
  \caption{Accuracy (\%) on the benchmarks in \cref{tab:main}. An asterisk marks a gap filled with our evaluation. Published scores follow the model citation unless a superscript cites a different source for the row or score. Input frames are counted before zooming (NR denotes an unreported count). For MLVU, EVA leaves the split unspecified, VideoMind reports M-Avg, and MACF uses the multiple-choice test set.}
  \label{tab:sota}
\end{table*}

\begin{table*}[!htbp]
  \centering
  \small
  \setlength{\tabcolsep}{4pt}
  \begin{tabular}{@{}l c cccc@{}}
    \toprule
    Model & Input frames & TempCompass & Video-TT & VCR & VideoMathQA \\
    \midrule
    \blocktitle{6}{Non-agentic \& non-latent} \\
    Video-R1~\cite{feng2025videor1} & 64 & 73.2 & \alignedbenchmarkscore{41.8}{\cite{hu2026videolatent}} & \alignedbenchmarkscore{50.8}{\cite{hu2026videolatent}} & \alignedbenchmarkscore{25.2}{\cite{hu2026videolatent}} \\
    Open-o3-Video~\cite{meng2025openo3}\textsuperscript{\cite{hu2026videolatent}} & 64 & -- & 39.7 & 49.2 & 25.0 \\
    \midrule
    \blocktitle{6}{Non-agentic \& latent} \\
    VideoLatent~\cite{hu2026videolatent} & 64 & 74.2 & 43.9 & 52.5 & 29.5 \\
    Mull-Tokens~\cite{ray2025mulltokens}\textsuperscript{\cite{hu2026videolatent}} & 64 & 73.6 & 41.1 & 50.6 & 25.0 \\
    STORM~\cite{liang2026storm} & 32 & 74.3 & -- & -- & -- \\
    DyLaR~\cite{xia2026dylar} & 16 & 72.4 & 40.0 & -- & -- \\
    \midrule
    \blocktitle{6}{Agentic \& latent (Ours)} \\
    \rowcolor{oursrow} \method (SFT + RL) & $64{+}\mathrm{zoom}$ & 72.0 & 41.1 & 52.5 & 22.6 \\
    \bottomrule
  \end{tabular}
  \caption{Accuracy (\%) on four additional benchmarks, with source citations as in \cref{tab:sota}.}
  \label{tab:sota-extra}
\end{table*}

\FloatBarrier
\section{Additional ablations}
\label{sec:suppl-ablations}

\begin{table*}[!htbp]
  \centering
  \small
  \setlength{\tabcolsep}{4pt}
  \begin{tabular}{@{}l r l ccccccc c@{}}
    \toprule
    & Latent & & & & & \multicolumn{2}{c}{MLVU} & & & \\
    \cmidrule(lr){7-8}
    Training set & (\%) & Phase & Video-MME & LongVB & LVBench & dev & test & VMMMU & LV-Reason & Avg. \\
    \midrule
    Text-only & 0.0 & SFT & 53.1 & 39.6 & 30.0 & 53.9 & 46.8 & 44.4 & 71.3 & 48.4 \\
    & & SFT + RL & 62.7 & 57.7 & 40.2 & 66.9 & 52.8 & 51.0 & 78.1 & 58.5 \\
    \midrule
    \blocktitle{11}{Five roles of $\mathcal{A}$} \\
    e50 & 14.1 & SFT & 55.1 & 46.3 & 32.9 & 57.5 & 47.4 & 47.4 & 70.6 & 51.0 \\
    & & SFT + RL & 58.7 & 49.2 & 36.9 & 61.5 & 51.2 & 49.8 & 76.7 & 54.9 \\
    \midrule
    \blocktitle{11}{All roles of $\mathcal{A}$} \\
    e30 (\method) & 22.9 & SFT & 54.3 & 41.6 & 31.7 & 56.9 & 48.0 & 41.6 & 71.9 & 49.4 \\
    & & SFT + RL & 62.3 & 59.5 & 42.6 & 68.0 & 58.0 & 51.6 & 80.1 & 60.3 \\
    \midrule
    e50 & 38.5 & SFT & 54.1 & 45.1 & 33.4 & 58.6 & 50.0 & 42.1 & 70.6 & 50.6 \\
    & & SFT + RL & 61.2 & 52.0 & 38.3 & 67.0 & 53.0 & 46.2 & 78.7 & 56.6 \\
    \midrule
    e70 & 52.7 & SFT & 55.1 & 47.3 & 34.9 & 58.3 & 47.8 & 42.4 & 67.4 & 50.5 \\
    & & SFT + RL & 60.8 & 53.9 & 38.5 & 65.5 & 51.6 & 49.0 & 77.7 & 56.7 \\
    \midrule
    no cut & 70.4 & SFT & 54.0 & 47.9 & 38.0 & 57.5 & 48.2 & 46.1 & 71.1 & 51.8 \\
    & & SFT + RL & 57.2 & 51.5 & 37.8 & 59.6 & 47.2 & 44.1 & 73.6 & 53.0 \\
    \bottomrule
  \end{tabular}
  \caption{Training sets of \cref{tab:latent-amount} on every benchmark, after SFT and after RL (accuracy, \%). Latent: share of model-written tokens in latent spans. Avg.: as in \cref{tab:main}.}
  \label{tab:suppl-latent-amount}
\end{table*}
\FloatBarrier

\noindent
\begin{minipage}[t]{0.63\linewidth}
  \vspace{0pt}
\Cref{tab:suppl-latent-amount} shows that all hybrid training sets outperform the text-only baseline on average after SFT. After RL, e30 achieves the highest mean accuracy (60.3\%). The training-stage ablation in \cref{tab:suppl-abl-arch} extends the e70 comparison in \Cref{tab:abl-sft} to e30.
\Cref{tab:suppl-abl-reward} shows that the answer-only reward achieves the highest mean accuracy (60.3\% vs.\ 57.3--60.0\%) and uses the fewest zoom calls per question (0.43 vs.\ 1.00--1.29).
For each RL run, we evaluate the earliest checkpoint that attains the highest held-out accuracy.
\end{minipage}\hfill%
\begin{minipage}[t]{0.34\linewidth}
  \vspace{0pt}
  \centering
  \small
  \setlength{\tabcolsep}{4pt}
  \begin{tabular}{@{}l c c@{}}
    \toprule
    Training stages & Avg. (e70) & Avg. (e30) \\
    \midrule
    All three stages & \textbf{50.5} & \textbf{49.4} \\
    w/o Stage 2 & 27.6 & 39.1 \\
    w/o Stage 3 & 38.6 & 38.4 \\
    \bottomrule
  \end{tabular}
  \captionof{table}{SFT training-stage ablation on the e70 and e30 datasets. All three stages are used in \method.}
  \label{tab:suppl-abl-arch}
\end{minipage}\par

\begin{table*}[!htbp]
  \centering
  \small
  \setlength{\tabcolsep}{4pt}
  \begin{tabular}{@{}l c ccccccc c@{}}
    \toprule
    & Zoom & & & & \multicolumn{2}{c}{MLVU} & & & \\
    \cmidrule(lr){6-7}
    Reward & calls & Video-MME & LongVB & LVBench & dev & test & VMMMU & LV-Reason & Avg. \\
    \midrule
    SFT only, no RL & 0.23 & 54.3 & 41.6 & 31.7 & 56.9 & 48.0 & 41.6 & 71.9 & 49.4 \\
    Answer only (\method) & 0.43 & 62.3 & \textbf{59.5} & 42.6 & \textbf{68.0} & \textbf{58.0} & 51.6 & \textbf{80.1} & \textbf{60.3} \\
    \midrule
    All three tool terms & 1.00 & 62.8 & 58.1 & 43.0 & 67.8 & 55.2 & \textbf{52.6} & 78.0 & 59.6 \\
    \quad w/o zoom bonus & 1.00 & 61.9 & 55.9 & 42.1 & 67.0 & 55.4 & 50.3 & 77.1 & 58.5 \\
    \quad w/o zoom cost & 1.29 & 61.6 & 55.3 & 39.1 & 65.1 & 52.4 & 51.2 & 76.7 & 57.3 \\
    \quad w/o sufficiency & 1.00 & \textbf{63.4} & 57.8 & \textbf{44.2} & 67.3 & 56.6 & 51.5 & 78.9 & 60.0 \\
    \bottomrule
  \end{tabular}
  \caption{Reward variants of \cref{tab:abl-reward} on all seven benchmarks (accuracy, \%). Zoom calls are averaged per question over the seven benchmarks. Avg. follows \cref{tab:main}. Bold marks the highest accuracy in each column.}
  \label{tab:suppl-abl-reward}
\end{table*}

\FloatBarrier
\begingroup
\color{black}
\section{Behaviour of \method}
\label{sec:suppl-results}

\noindent
\begin{minipage}[t]{0.54\linewidth}
  \vspace{0pt}
\paragraph{When does \method zoom?}
Across the seven benchmarks in \cref{tab:main}, \method calls the zoom tool on an average of 36.8\% of questions.
On every benchmark, \method zooms more often on questions the base model answers incorrectly. The mean zoom rate is 41.8\% for those questions and 30.9\% for questions the base model answers correctly, as in \cref{tab:suppl-zoom}.
\end{minipage}\hfill%
\begin{minipage}[t]{0.43\linewidth}
  \vspace{0pt}
  \centering
  \footnotesize
  \setlength{\tabcolsep}{4pt}
  \begin{tabular}{@{}l ccc@{}}
    \toprule
    & \multicolumn{2}{c}{Base model answer} & \\
    \cmidrule(lr){2-3}
    Benchmark & Incorrect & Correct & All \\
    \midrule
    Video-MME & 34.1 & 22.8 & 28.1 \\
    LongVideoBench & 53.0 & 40.6 & 47.0 \\
    LVBench & 62.7 & 46.8 & 58.0 \\
    MLVU dev & 52.2 & 41.7 & 46.8 \\
    MLVU test & 46.7 & 34.1 & 41.4 \\
    Video-MMMU & 29.6 & 22.0 & 25.8 \\
    LongVideo-Reason & 14.3 & 8.3 & 10.1 \\
    \midrule
    \textbf{Mean} & \textbf{41.8} & \textbf{30.9} & \textbf{36.8} \\
    \bottomrule
  \end{tabular}
  \captionof{table}{Percentage of questions on which \method makes at least one zoom call. The Incorrect and Correct columns group questions by whether the base model (Qwen2.5-VL-7B with the same zoom tool) answers correctly. The mean weights each benchmark equally.}
  \label{tab:suppl-zoom}
\end{minipage}\par
\FloatBarrier
\endgroup

\section{Qualitative examples}
\label{sec:suppl-examples}

\definecolor{exlatent}{HTML}{2A78D6}
\definecolor{exzoom}{HTML}{E39B2D}
\definecolor{exzoombg}{HTML}{FCF1DF}
\newcommand{\exhead}[1]{\textbf{#1.}\ }
\newcommand{\latentsteps}[1]{\foreach \i in {1,...,#1}{\textcolor{exlatent}{\rule[-0.2ex]{0.32em}{1.35ex}}\hspace{0.08em}\allowbreak}}
\newcommand{\latentchip}{\tikz[baseline=(c.base)]\node[fill=exlatent,text=white,rounded corners=1pt,inner xsep=1.4pt,inner ysep=0.6pt,font=\tiny\bfseries](c){latent};}
\newcommand{\zoomcall}[1]{\newline\tikz[baseline=(c.base)]\node[fill=exzoombg,draw=exzoom,line width=0.4pt,rounded corners=1pt,inner xsep=1.4pt,inner ysep=0.8pt,font=\ttfamily\tiny](c){\textless video\_zoom\textgreater\ #1\ \textless/video\_zoom\textgreater};}

\begin{figure*}[!htbp]
  \centering
  \includegraphics[width=\textwidth]{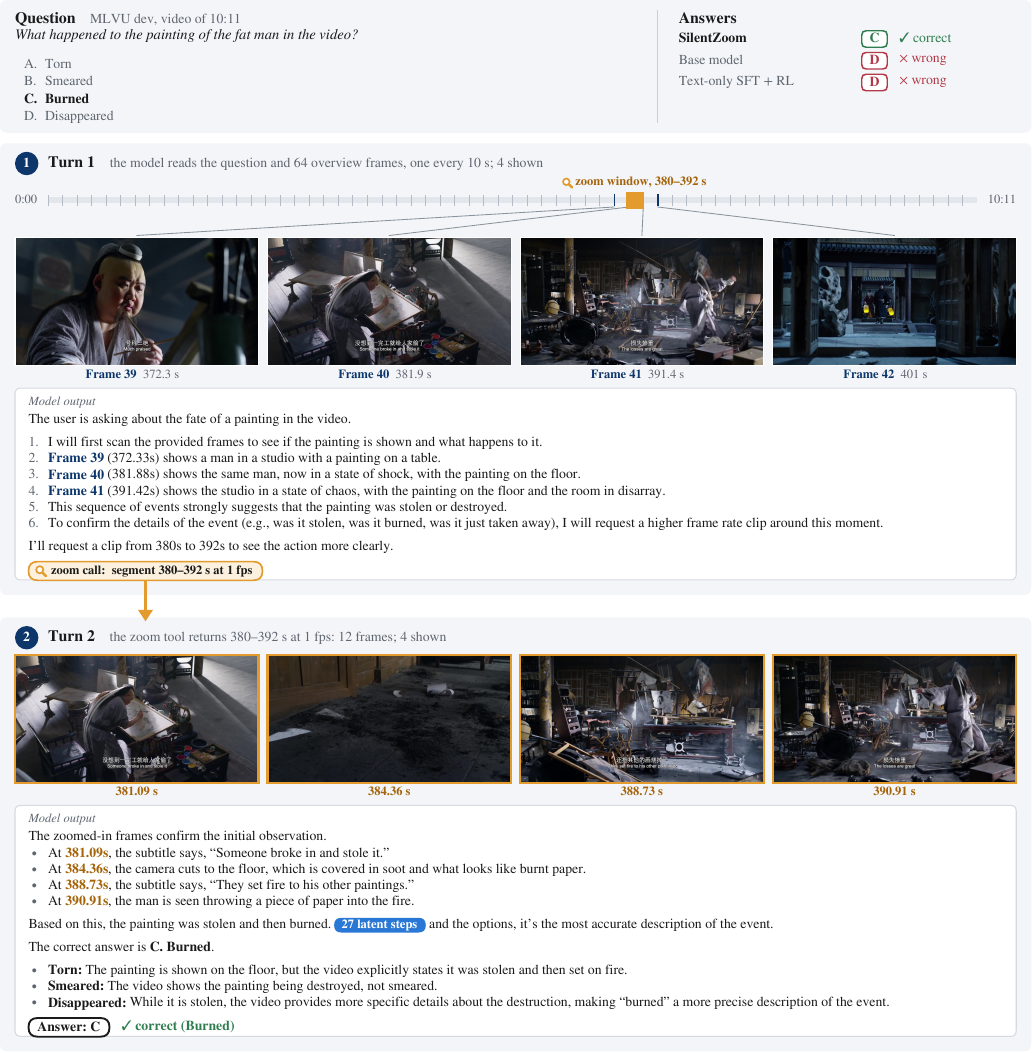}
  \caption{\textbf{Evidence in a short clip} (MLVU dev, 10:11 video). Top: the question with the correct option in bold, and the answers of \method, the base model and Text-only SFT + RL. Turn~1: a timeline of the whole video with one tick per overview frame, four of the 64 overview frames, and the model output, which ends with the zoom call (amber). Turn~2: frames of the zoomed clip and the model output; each blue pill is one latent span. Overview frames \#39--\#41 show the painter at work and then his ransacked studio, but not what happened to the painting. \method zooms into 380--392\,s, and the clip carries the subtitles ``Someone broke in and stole it'' and ``They set fire to his other paintings'', which the model quotes before answering Burned (C); the base model and Text-only SFT + RL answer Disappeared (D). The latent span (27 latent steps) follows the written conclusion, in place of the comparison with the options.}
  \label{fig:suppl-ex-subtitles}
\end{figure*}

\begin{figure*}[!htbp]
  \centering
  \includegraphics[width=\textwidth]{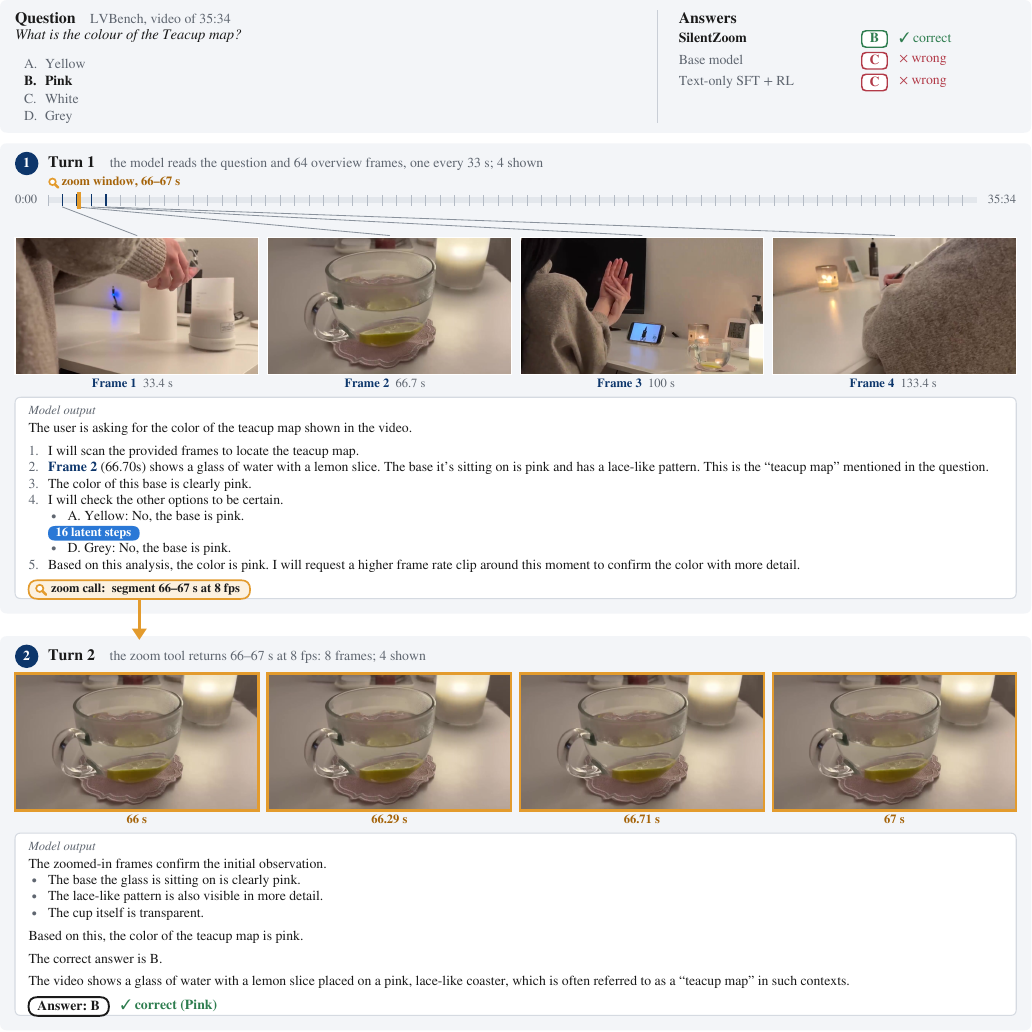}
  \caption{\textbf{Written evidence, latent routine steps} (LVBench, 35:34 video; layout as in \cref{fig:suppl-ex-subtitles}). The decisive observation, a pink lace coaster under the glass in overview frame \#2, remains written, and a latent span of 16 steps stands where the checks of options B and C would be written; a 1-second zoom confirms the colour. The base model and Text-only SFT + RL answer C (white).}
  \label{fig:suppl-ex-mat}
\end{figure*}

\begin{figure*}[!htbp]
  \centering
  \includegraphics[width=\textwidth]{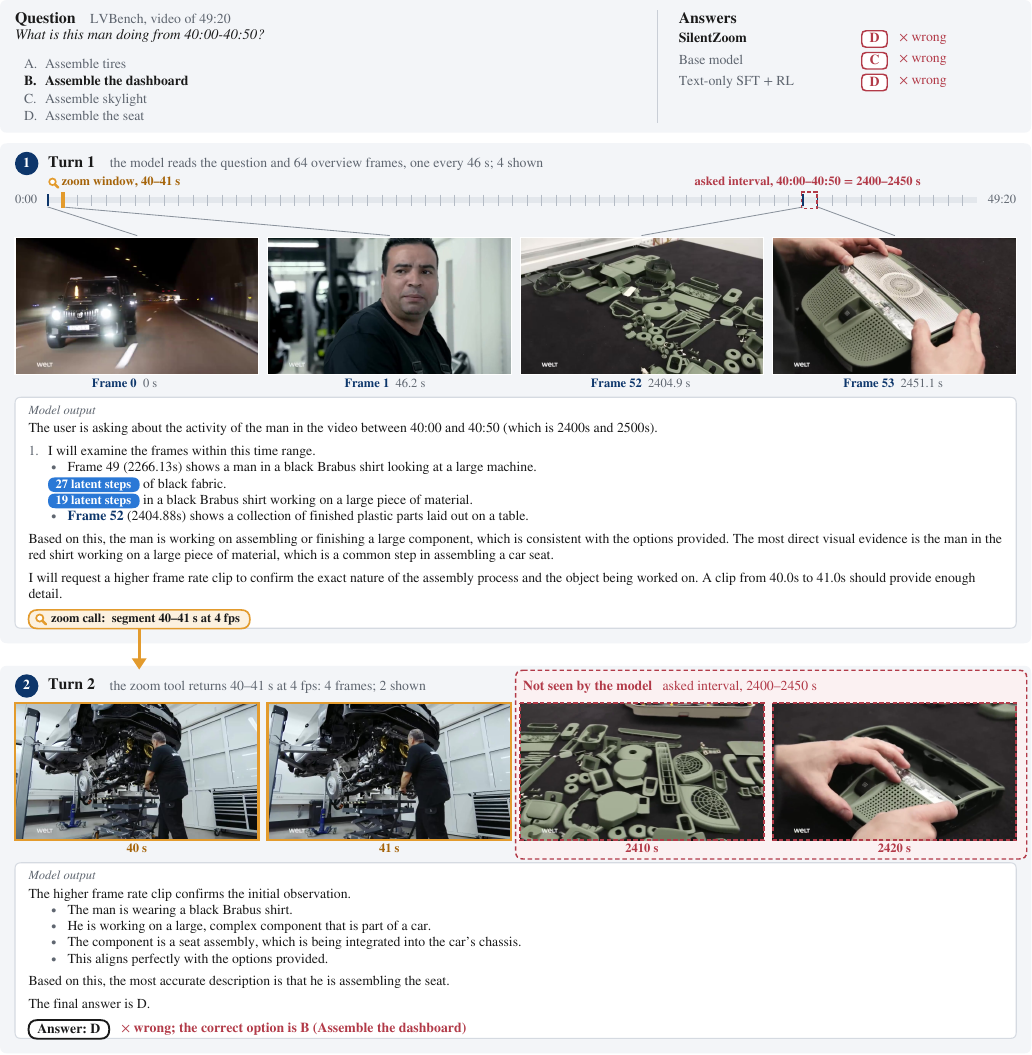}
  \caption{\textbf{Failure: zoom outside the asked interval} (LVBench, 49:20 video; layout as in \cref{fig:suppl-ex-subtitles}). In its reasoning, the model correctly converts 40 minutes to 2400\,s and cites overview frame \#52 (2404.9\,s), which lies within the requested interval. In the tool call, it uses the minute value as seconds and requests 40.0--41.0\,s. The clip shows work under a lifted car, which the model describes as seat assembly (D); the asked interval, which the model never requested (red, dashed; two of its frames are shown beside the zoomed clip), shows dashboard parts being assembled (B). Text-only SFT + RL also answers D. Two latent spans, of 27 and 19 latent steps. The failure recurs on questions that name a time: on the 210 LVBench questions whose text names a time, \method zooms on 121, and its zoom window covers the named time in 34 of them (28\%), with 62\% accuracy on these 34 and 41\% on the other 87. Text-only SFT + RL shows the same weakness (8 of its 24 zooms cover the named time), so it is not an effect of latent reasoning.}
  \label{fig:suppl-ex-fail}
\end{figure*}

\Cref{fig:suppl-ex-subtitles,fig:suppl-ex-mat,fig:suppl-ex-fail} show three trajectories of \method, one from MLVU dev and two from LVBench. Each example shows the overview frames, the requested clip, and the model's written reasoning, with latent spans marked in blue.

\end{document}